\documentclass[journal]{IEEEtran}

\usepackage{times}
\usepackage{algorithm}
\usepackage{algorithmic}
\usepackage{amsmath}

\usepackage{amsthm}
\usepackage{amssymb}
\usepackage{mathtools}
\usepackage{bm}
\usepackage{graphicx}
\usepackage{caption}
\usepackage{subcaption}
\usepackage{float}
\usepackage[dvipsnames]{xcolor}
\usepackage{multirow}
\usepackage{booktabs}
\usepackage{array}
\usepackage{colortbl}

\usepackage[
    style=ieee,
    doi=false,
    isbn=false,
    url=false,
    eprint=false,
    backend=bibtex,
    natbib=true
    ]{biblatex}
\bibliography{references}

\usepackage{hyperref}
\newtheorem{defn}{Definition}

\newtheorem{lem}[defn]{Lemma}
\newtheorem{prop}[defn]{Proposition}
\newtheorem{assum}[defn]{Assumption}

\newtheorem{thm}[defn]{Theorem}
\newtheorem{cor}[defn]{Corollary}

\providecommand{\methodname}{\text{FLINT}}

\newcommand{\R}{\mathbb{R}}

\newcommand{\norm}[1]{\left\lVert #1 \right\rVert}
\newcommand{\abs}[1]{\left\lvert #1 \right\rvert}
\newcommand{\inner}[2]{\left\langle #1, #2 \right\rangle}
\newcommand{\proj}[1]{\left[ #1 \right]_{+}}          %
\newcommand{\tran}{^{\top}}

\newcommand{\defeq}{\coloneqq}
\newcommand{\half}{\tfrac{1}{2}}

\newcommand{\cdist}{F}                                 %
\newcommand{\cdistc}{F_{\mathrm{c}}}                   %
\newcommand{\cframe}{\bar{F}}                          %
\newcommand{\trajspace}{\mathcal{X}}                   %
\newcommand{\admset}{\trajspace_{\mathrm{adm}}}        %
\newcommand{\runcost}{L_{0}}                           %
\newcommand{\lipdrift}{L_{1}}                          %
\newcommand{\lipdist}{L_{2}}                           %
\newcommand{\ctrlweight}{W}                            %
\newcommand{\ELop}{\nabla \action}   %
\newcommand{\fcbound}{b_{F}}                           %
\newcommand{\actbound}{\bar{S}}                        %
\newcommand{\basin}{\Omega}                            %
\newcommand{\intpath}{\widetilde{\state}}              %
\newcommand{\etac}{\eta_{\mathrm{c}}}                  %
\newcommand{\etau}{\eta_{\mathrm{u}}}                  %
\newcommand{\coa}{\alpha_{0}}                          %
\newcommand{\cob}{\beta_{0}}                           %
\newcommand{\uenergy}{C_{u}}                           %
\newcommand{\mismen}{E_{\mathrm{c}}}                   %
\newcommand{\ctrlen}{E_{\mathrm{u}}}                   %

\newcommand{\nq}{n_q}                                  %
\newcommand{\na}{n_a}                                  %
\newcommand{\nx}{n_x}                                  %
\newcommand{\ctrl}{u}                                  %
\newcommand{\ctrldum}{\xi}                             %
\newcommand{\state}{X}                                 %
\newcommand{\Xzero}{X_0}                               %
\newcommand{\Xf}{X_{\mathrm{f}}}                       %
\newcommand{\thoriz}{T}                                %

\newcommand{\kaghf}{k}                                 %
\newcommand{\Lagr}{L}                                  %
\newcommand{\action}{S}                                %
\newcommand{\dec}{z}                                   %
\newcommand{\Nseg}{N}                                  %
\newcommand{\hnode}{h}                                 %
\newcommand{\homotopy}{s}                              %
\newcommand{\drift}{F_{\mathrm{d}}}                    %
\newcommand{\dimz}{n_{\dec}}                           %

\newcommand{\con}{c}                                   %
\newcommand{\ncon}{m}                                  %
\newcommand{\rcap}{r_{\mathrm{cap}}}                   %
\newcommand{\softplus}[2]{\mathrm{sp}\!\left(#1;\, #2\right)}   %
\newcommand{\sharpness}{\sigma}                        %

\newcommand{\outidx}{\ell}                             %
\newcommand{\inidx}{j}                                 %
\newcommand{\nodeidx}{i}                               %
\newcommand{\AL}{\mathcal{L}}                          %
\newcommand{\ALrho}{\AL_{\pen}}                        %
\newcommand{\mult}{\mu}                                %
\newcommand{\pen}{\rho}                                %
\newcommand{\pengrowth}{\gamma}                        %
\newcommand{\peneta}{\eta_{\pen}}                      %
\newcommand{\famidx}{f}                                %

\newcommand{\prox}{\lambda}                            %

\newcommand{\schedscale}{\eta_{\prox}}                 %
\newcommand{\schedcone}{c_1}                           %
\newcommand{\schedctwo}{c_2}                           %
\newcommand{\nuone}{\nu_1}                             %
\newcommand{\nutwo}{\nu_2}                             %
\newcommand{\zetaone}{\zeta_1}                         %
\newcommand{\zetatwo}{\zeta_2}                         %
\newcommand{\schedfloor}{\delta}                       %

\newcommand{\eqrows}{\mathcal{E}}                      %
\newcommand{\ineqrows}{\mathcal{I}}                    %
\newcommand{\declset}{\mathcal{A}}                     %
\newcommand{\decleq}{\declset_{\mathrm{E}}}            %
\newcommand{\declineq}{\declset_{\mathrm{I}}}          %
\newcommand{\row}{\bar{\con}}                          %
\newcommand{\interp}[2]{\state(#1;\,#2)}                %

\newcommand{\famset}{\mathcal{F}}                      %
\newcommand{\famviol}{\omega}                          %
\newcommand{\famfeas}{\chi}                            %
\newcommand{\famtol}{\varepsilon_{\famidx}}            %
\newcommand{\midtol}{\varepsilon_{\outidx}}            %
\newcommand{\proxj}{\prox_{\inidx}}                    %
\newcommand{\jresj}{r_{\inidx}}                        %
\newcommand{\proxsub}{\widetilde{\AL}_{\inidx}}        %
\newcommand{\pit}{y}                                   %
\newcommand{\ndir}{\Delta\dec}                         %
\newcommand{\lsstep}{\vartheta}                        %
\newcommand{\armijo}{c_{\mathrm{A}}}                   %

\newcommand{\genfun}{\varphi}                          %
\newcommand{\klexp}{\theta}                            %
\newcommand{\klmod}{c_{K}}                             %
\newcommand{\klmodi}[1]{c_{K,#1}}                      %
\newcommand{\lyap}{V}                                  %
\newcommand{\lyapexp}{\alpha}                          %
\newcommand{\lyapc}{c}                                 %
\newcommand{\rescale}{\beta}                           %
\newcommand{\settle}{T_{\mathrm{s}}}                   %
\newcommand{\innerbound}{K_{\mathrm{p}}}               %

\newcommand{\limval}{\genfun^{\star}}                  %

\newcommand{\iqr}[2]{\,{\scriptsize(#1--#2)}}   %

\title{\LARGE \bf \methodname{}: Finite-Time Heat-Flow Integration for Nonconvex Trajectory Optimization}

\author{Ram Vasudevan, Ryan Tsai, Seth Isaacson, and C\'esar E. Ramos Chuquiure%
  \thanks{This work was supported by AFOSR MURI FA9550-23-1-0400.}%
  \thanks{R. Vasudevan is with the Department of Robotics and the Department of Mechanical Engineering, University of Michigan, Ann Arbor, MI 48109, USA.
  R. Tsai, S. Isaacson, and C. E. Ramos Chuquiure are with the Department of Robotics, University of Michigan, Ann Arbor, MI 48109, USA.
  \{ramv, ryantsai, sethgi, cesarch\}@umich.edu.}%
}

\begin{document}

\maketitle

\begin{abstract}
Trajectory optimization can synthesize highly dynamic robot behaviors, but computing these trajectories under collision, contact, and input constraints can take seconds to minutes.
Reducing solve times to milliseconds could enable robots to replan as their environment changes and would allow trajectory optimization to run inside control loops or learning pipelines.
To address this gap, this paper introduces \methodname{}, a trajectory optimizer based on the  Affine Geometric Heat Flow, a partial differential equation whose evolution drives trajectories toward low-cost solutions.
\methodname{} uses an adaptive step numerical simulation scheme to construct a solution to the affine geometric heat flow and an augmented-Lagrangian method to handle constraints.
Motivated by the theory of finite-time gradient flows, this paper bounds the steps \methodname{} needs to reach a chosen stationarity tolerance for each augmented Lagrangian subproblem.
In addition, this paper shows how to  compute control inputs from the planned trajectory and bound how closely those inputs reproduce the planned motion in the robot model.
Experiments on a 7-joint arm, a mobile manipulator in point-cloud scenes, and a 22-joint humanoid demonstrate \methodname{} computes constrained trajectories in tens of milliseconds, between one and four orders of magnitude faster than other trajectory optimizers while maintaining comparable or better success rates.
The project page can be found at \url{https://roahmlab.github.io/FLINT/}.
\end{abstract}


\section{Introduction}
\label{sec:intro}

Robots that reach into cluttered shelves, carry objects through apartments, or walk up stairs can plan their motions using trajectory optimization.
This approach treats trajectory design as an optimal control problem, minimizing a cost subject to the equations of motion, path constraints, and endpoint constraints.
These problems are difficult to solve because robot dynamics are nonlinear and high dimensional for systems with many degrees of freedom. 
Collision avoidance, contact, and input limits can introduce further nonlinear, nonconvex constraints.
As a result, challenging problems can take seconds to minutes to solve.
Reducing solve times to milliseconds would let robots replan as their environment changes and could enable the use of trajectory optimization inside a control loop or a learning pipeline.

\begin{figure}[t]
  \centering
  \includegraphics[width=0.49\columnwidth]{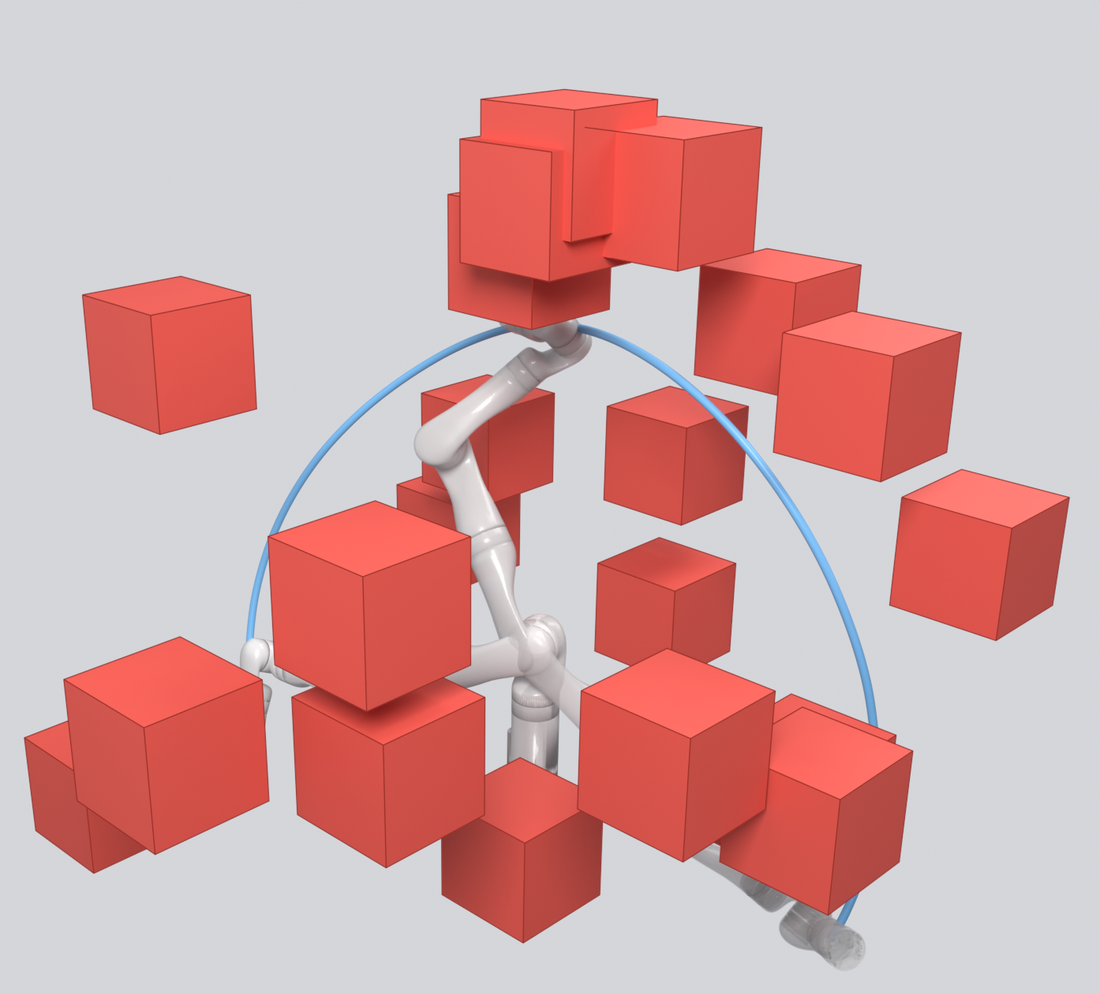}\hfill
  \includegraphics[width=0.49\columnwidth]{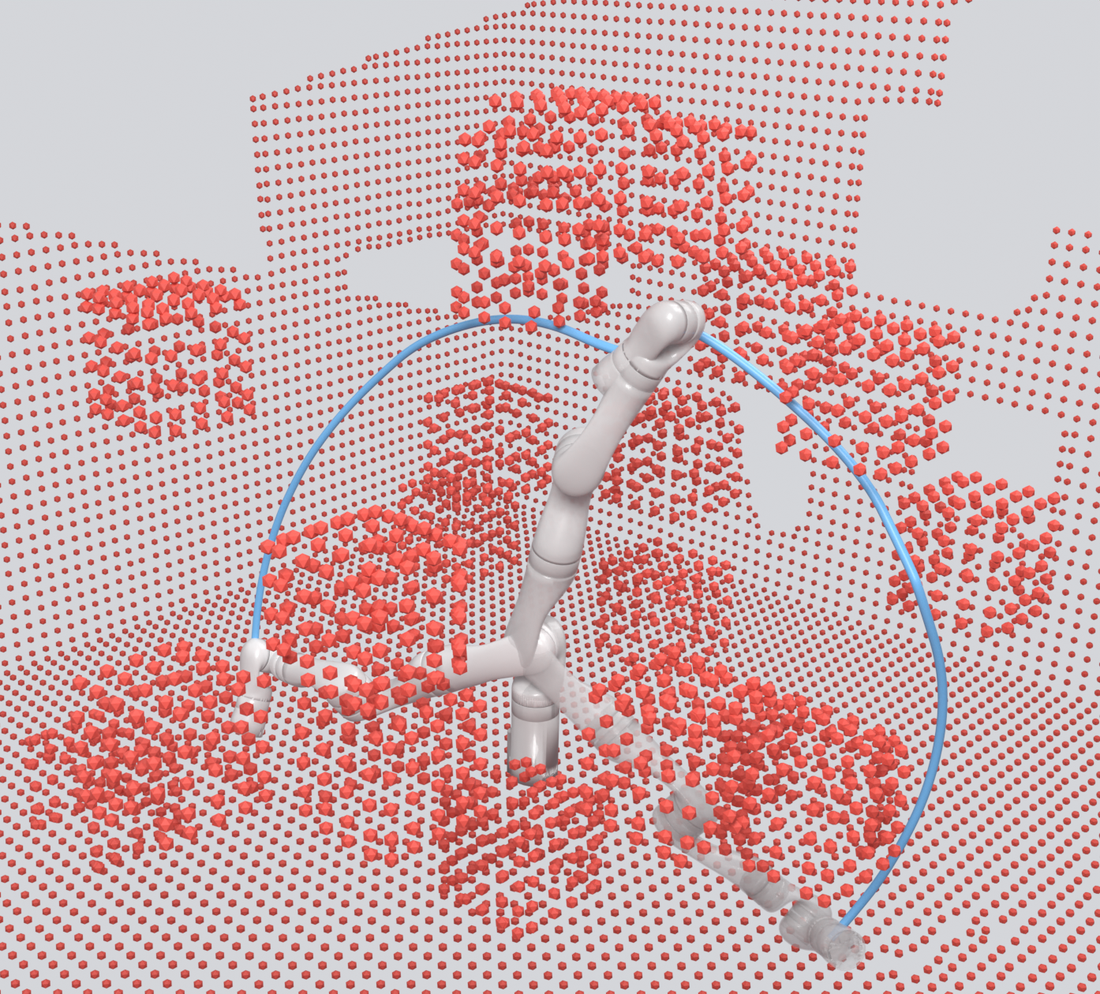}\\[2pt]
  \includegraphics[width=0.63\columnwidth]{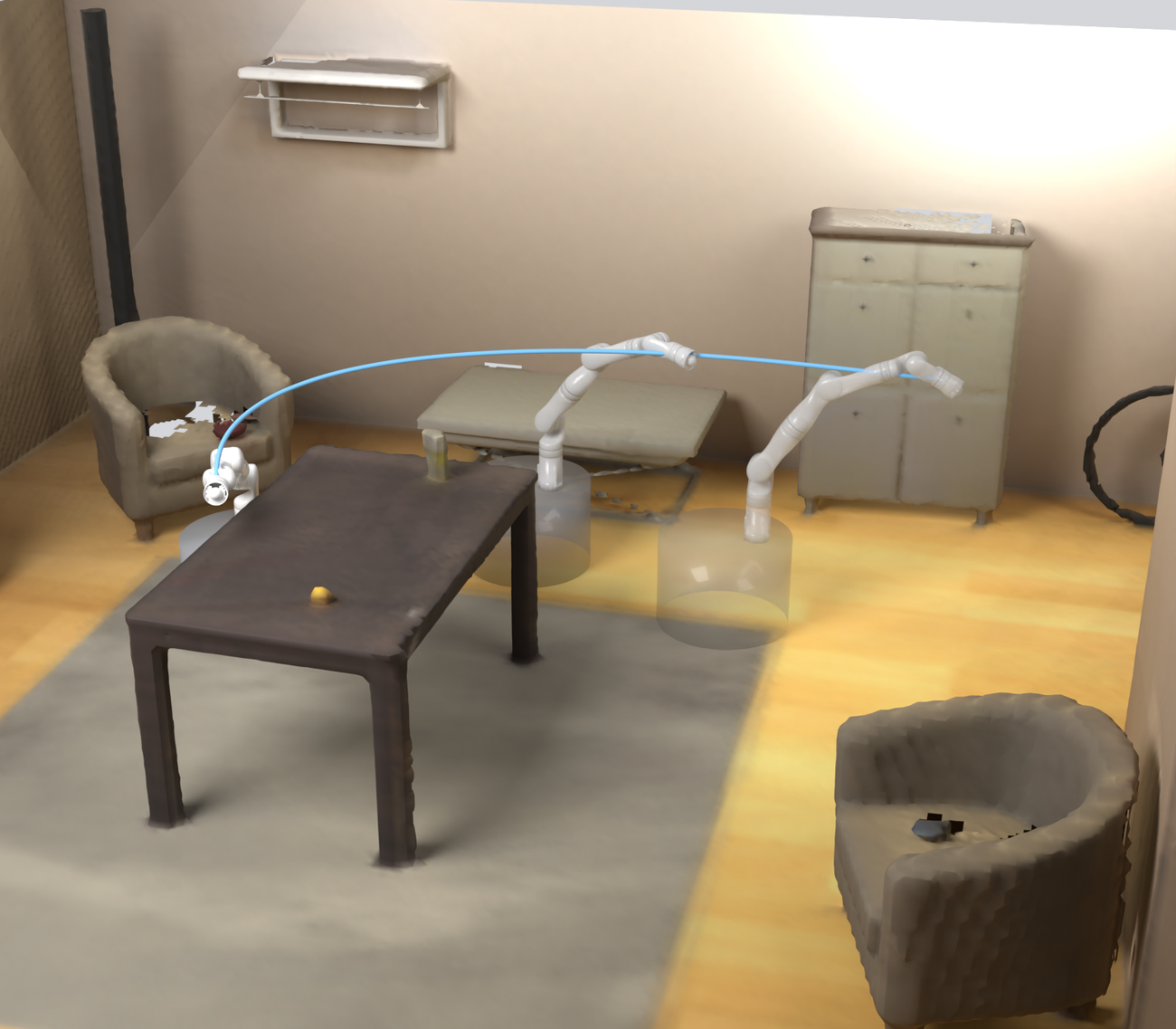}\hfill
  \includegraphics[width=0.35\columnwidth]{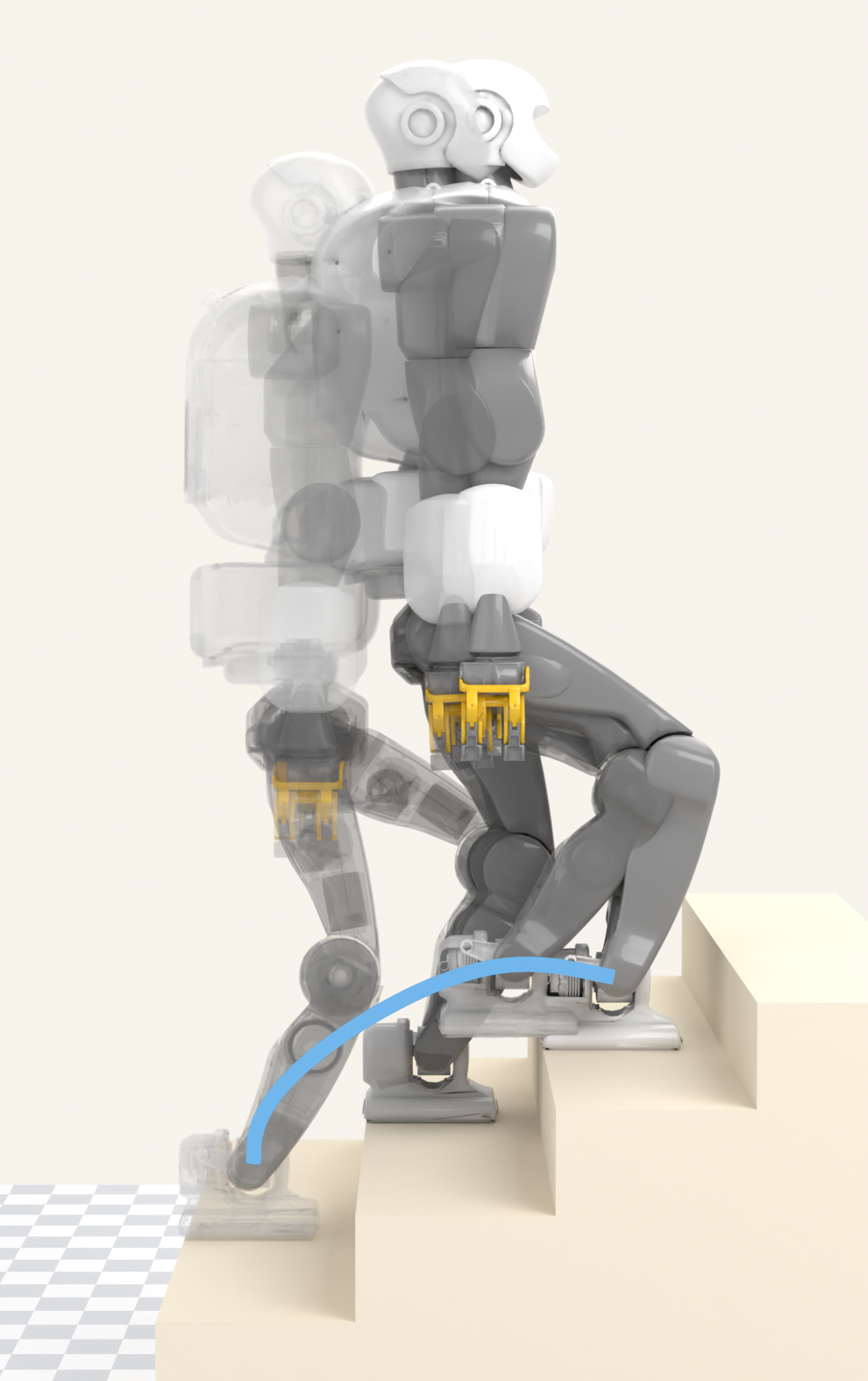}
  \caption{\methodname{} deforms an initial curve in state space into a dynamically feasible, constraint-satisfying trajectory. 
  Each panel shows the plan at its start, middle, and end; later poses are more opaque, and the blue curve is the path of the end effector or of the swing foot. 
  Top: a 7-joint arm plans through 20 box obstacles (red) and through the sensed point cloud of the same scene. 
  Over the 100 scenes with 20 obstacles, the median solve times are 11 and 17~ms. 
  Bottom left: a mobile manipulator in a simulated ReplicaCAD apartment~\cite{szot2021habitat} drives around the end of a table while its arm swings from pointing away to a goal just above the table top. 
  The plan uses a point-cloud representation of the room. Over the 58 rooms of this benchmark, the median solve time is 20~ms. 
  Bottom right: the Talos humanoid, planned over 18 coordinates, climbs stairs subject to input, contact, and collision-avoidance constraints. 
  \methodname{} solves this periodic stair gait from a standing initial guess in 263~ms.}
  \label{fig:cover}
\end{figure}

One approach to address these computational challenges is the Affine Geometric Heat Flow (AGHF)~\cite{liu2019aghf}, which evolves arbitrary curves according to a partial differential equation that decreases a user-specified objective.
As a result, optimization can begin from a curve that does not satisfy the equations of motion.
Existing AGHF solvers discretize this PDE in physical time
and integrate the resulting system of ordinary differential equations
over a virtual time~\cite{phlame2025}.
These methods choose step sizes to control integration error, but large constraint or dynamics violations can make the flow stiff and expensive to integrate.

To address this limitation, this paper introduces \methodname{}, a trajectory optimizer based on the AGHF with an adaptive implicit integration method. 
Its step size depends on stationarity and constraint residuals, and an augmented-Lagrangian method handles constraints.
The contributions of this paper are as follows:
\begin{enumerate}
\item An implicit method for the discretized heat flow, with a bound on the number of steps needed to reach a prescribed
stationarity tolerance for each fixed augmented-Lagrangian subproblem.
In addition, the paper gives explicit conditions under which the adaptive step size yields superlinear convergence (Sec.~\ref{sec:method}).
\item An augmented-Lagrangian constraint formulation with exact block-banded Hessians and free or coupled endpoints, covering point-to-point, workspace-goal, and periodic-gait problems (Secs.~\ref{sec:method} and~\ref{sec:extensions}).
\item  A bound on how closely the controls extracted from a planned trajectory reproduce that motion in the robot model (Sec.~\ref{sec:heatflow}).
\end{enumerate}
\methodname{} is extensively evaluated on a Kinova Gen3 arm, a TidyBot mobile manipulator, the Digit and Talos humanoids, and a nonholonomic unicycle.
Experiments cover a wide array of geometric and point-cloud obstacle representations and compare \methodname{} with a broad range of state-of-the-art trajectory optimizers and even motion planners~\cite{verschueren2022acados,jallet2025proxddp,holmes2020armtd,blaze2025,zucker2013chomp,mastalli2022feasibility,sundaralingam2023curobo,le2023mpot,phlame2025,zhang2024raptor,michaux2024sparrows,schulman2014trajopt}.
Across these comparisons, \methodname{} computes constrained trajectories in tens of milliseconds and is between one and four orders of magnitude faster than other trajectory optimizers with comparable or better success rates (Sec.~\ref{sec:experiments}).

The remainder of the paper is organized as follows.
Section~\ref{sec:related} provides an overview of related methods and their tradeoffs.
Section~\ref{sec:problem} states the problem formulation and its assumptions. Section~\ref{sec:heatflow} describes the affine geometric heat flow and its discretization. 
Section~\ref{sec:method} introduces the solver and its convergence analysis. 
Section~\ref{sec:extensions} provides implementation details for our solver and describes several extensions.
Section~\ref{sec:experiments} reports our experiments and compares our results to current state-of-the-art methods. 
Figure~\ref{fig:overview} summarizes how Sections~\ref{sec:problem}--\ref{sec:method} fit together.

\section{Related Work}

\label{sec:related}

Trajectory optimizers can be categorized by three choices: how they incorporate robot dynamics, how they represent and enforce constraints, and how they update candidate trajectories.
These choices dictate computational cost and convergence guarantees.
This section reviews prior work along these dimensions and explain \methodname{}'s choices.

\subsection{Dynamics Formulation}
Trajectory optimizers represent dynamics through explicit constraints, forward simulation, inverse dynamics, or penalties on dynamics violations.
Direct collocation methods~\cite{betts2010} encode dynamics as equality constraints in a nonlinear program.
Acados~\cite{verschueren2022acados} uses multiple shooting over intervals and imposes equality constraints between them.
Standard DDP obtains state trajectories by forward simulation.
Crocoddyl~\cite{mastalli2022feasibility,carpentier2019} and Aligator~\cite{jallet2025proxddp} implement DDP-type methods that exploit this temporal structure, with feasibility-driven and proximal variants allowing dynamics violations during optimization.
RAPTOR~\cite{zhang2024raptor} parameterizes joint trajectories  and computes control inputs through inverse dynamics.

The Affine Geometric Heat Flow~\cite{liu2019homotopy, liu2019aghf} enforces dynamic feasibility by penalizing velocities that the control inputs cannot produce.
This approach has been extended to handle partially specified endpoints~\cite{liu2020freeterminal}, state constraints~\cite{fan2020midair}, and robotic systems~\cite{fan2021legged, phlame2025, blaze2025}.
Building on these results, this paper bounds how closely the control computed from any candidate curve reproduces that curve in the robot model (Sec.~\ref{sec:heatflow}).

\subsection{Constraint Modeling and Enforcement}

Constraint handling involves three choices: which constraints to model, how to represent obstacles, and how to enforce constraints numerically.
Many optimization-based motion planners, including CHOMP~\cite{zucker2013chomp}, TrajOpt~\cite{schulman2014trajopt}, MPOT~\cite{le2023mpot}, cuRobo~\cite{sundaralingam2023curobo}, ARMTD~\cite{holmes2020armtd}, SPARROWS~\cite{michaux2024sparrows}, and SPLANNING~\cite{michaux2024splanning}, focus only on collision avoidance and joint motion limits.
In contrast, planning with full robot dynamics allows constraints on inputs, contact wrenches, and impacts to be considered during optimization.
These capabilities are critical for generating dynamic motions.
Nevertheless, if one is only interested in collision avoidance in cluttered scenes, optimization-based motion planners are considered the state of the art.

Collision constraint evaluation is dictated by scene representation.
Common choices include signed distance fields \cite{zucker2013chomp}, convex geometries \cite{schulman2014trajopt, holmes2020armtd, michaux2024splanning}, cuboids and meshes \cite{sundaralingam2023curobo}, and Gaussian splats \cite{michaux2024splanning}.
These choices affect the quality of constraint satisfaction and the cost of constraint evaluation in the real world.
Supporting multiple representations enables a planner to adapt to diverse environments and sensing pipelines.

Trajectory optimizers enforce constraints using either penalty or multiplier methods.
Penalty methods include constraint violations in the objective.
Unfortunately, fixed penalty weights can leave residual violations.
CHOMP, MPOT, cuRobo, and many AGHF methods are penalty methods.
TrajOpt uses hinge penalties and increases their weights when constraint  violations remain.
Multiplier-based methods update a multiplier for each constraint
as the trajectory is refined.
Aligator, acados, and RAPTOR implement multipliers inside their Newton-type solvers, ARMTD and SPARROWS through Ipopt, and EL-AGHF~\cite{kim2025elaghf} adds multipliers to the AGHF.

\methodname{} incorporates collision avoidance and robot dynamics constraints and enforces them through the augmented Lagrangian of Hestenes, Powell, and Rockafellar~\cite{hestenes1969, powell1969, rockafellar1973, rockafellar1976, bertsekas1982}.
The collision constraint computes the distance to a closed set which allows for a variety of representations including spheres, boxes, and even sensed point clouds (Secs.~\ref{sec:method} and~\ref{sec:extensions}).

\begin{figure*}[t]
  \centering
  \includegraphics[width=\textwidth]{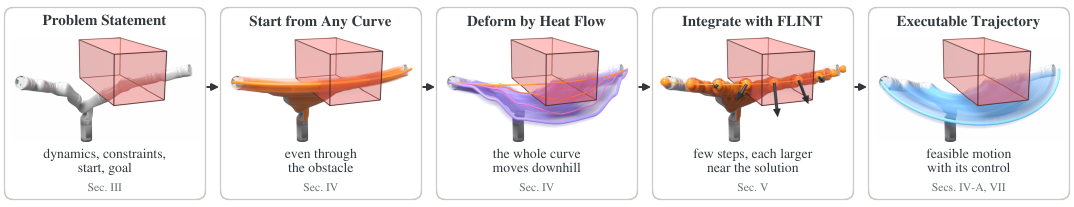}
  \caption{Overview of \methodname{} on a Kinova reaching task.
  The problem (Sec.~\ref{sec:problem}) asks for a trajectory from a start state to a goal that satisfies the dynamics and the constraints.
  The initial guess can be any curve between the endpoints, including one that passes through an obstacle.
  The affine geometric heat flow (Sec.~\ref{sec:heatflow}) deforms the whole curve along its evolution and decreases its action.
  \methodname{} numerically solves the heat flow using integration with implicit proximal steps whose size grows as the residual decreases (Sec.~\ref{sec:method}).
  The output is a trajectory together with the control that executes it (Secs.~\ref{sec:heatflow} and~\ref{sec:experiments}).}
  \label{fig:overview}
\end{figure*}

\subsection{Numerical Methods and Convergence}

Traditional optimization based methods construct and solve local approximations of the optimization problem.
Acados uses sequential quadratic programming with local convergence rates dependent on the Hessian model used.
TrajOpt uses sequential convex optimization and applies trust regions to control updates when convex approximations are inaccurate.
Crocoddyl and Aligator use Riccati recursions to solve local approximations of the control problem. 
In Crocoddyl's Box-FDDP method, the forward pass monotonically reduces dynamics violations from an infeasible initial trajectory~\cite{mastalli2022feasibility}.
These approaches converge quickly when their local models are accurate.
Their computational cost depends on both constructing these models and exploiting their structure when solving them.

Several planners avoid forming Hessians explicitly. 
CHOMP uses covariant gradient updates, cuRobo uses L-BFGS to approximate curvature, and MPOT uses derivative-free optimal-transport updates.
CuRobo and MPOT exploit parallel computation across candidate trajectories.
MPOT establishes a tolerance-dependent iteration bound for its analyzed Sinkhorn update under smoothness and sampling assumptions.

AGHF methods discretize the trajectory in physical time thereby converting the AGHF partial differential equation into a system of ordinary differential equations.
Numerical ODE solvers choose their step sizes to control local integration error.
Large penalties or multipliers can make the flow stiff, making numerical solving the ordinary differential equation time-consuming.
In particular, these results do not themselves bound the number of numerical integration steps needed to reach a stationarity tolerance.

On the other hand, finite-time and fixed-time stability theory~\cite{bhat2000,polyakov2012} provides conditions under which continuous flows reach equilibria in finite time.
These ideas have been extended to convex optimization problems~\cite{garg2021,ozaslan2024}.
These results motivate the step-size rule in \methodname{}.
In particular, the solver selects step sizes from stationarity and constraint residuals, and computes each implicit step by solving a proximal subproblem with Newton's method.
Section~\ref{sec:method} analyzes the resulting discrete iteration and bounds the number of accepted proximal steps needed to reach a prescribed stationarity tolerance
for each fixed augmented-Lagrangian subproblem.

\section{Problem Formulation}
\label{sec:problem}

This section states the problem that the paper solves.
Figure~\ref{fig:overview} shows this problem and provides an overview of how the rest of the paper is organized.
Consider a control-affine system with state $\state(t) \in \R^{\nx}$ and control input $\ctrl(t) \in \R^{\na}$:
\begin{equation}\label{eq:affine_sys}
  \dot{\state}(t) = \drift\bigl(\state(t)\bigr) + \cdist\bigl(\state(t)\bigr)\,\ctrl(t),
\end{equation}
where $\drift : \R^{\nx} \to \R^{\nx}$ is the drift vector field, the columns of $\cdist : \R^{\nx} \to \R^{\nx \times \na}$ are the control vector fields, and $\na \leq \nx$.
A \emph{trajectory} is a function $\state : [0, \thoriz] \to \R^{\nx}$.
We initially assume both boundary states are prescribed (Dirichlet): $\state(0) = \Xzero$ and $\state(\thoriz) = \Xf$ for given $\Xzero, \Xf \in \R^{\nx}$.
In Sec. \ref{sec:extensions}, we relax this assumption and address two further boundary constraints: a free endpoint constrained to a manifold, e.g., reaching a workspace goal with the terminal configuration free, and endpoints coupled by a map, e.g., the leg-swap periodicity of a walking gait.

Each path constraint is defined by a scalar function $\con_a:\R^{\nx}\times\R^{\na}\to\R$ that may depend on the state, the control input, or both.
The finite index set is $\declset=\decleq\cup\declineq$, where $\decleq$ indexes the equality constraints and $\declineq$ indexes the inequality constraints.
The cost is a running cost $\runcost : \R^{\nx} \times \R^{\na} \to \R$.
Assume there exists $\ell_{\min}\in\R$ such that $\runcost(y,\ctrldum)\geq\ell_{\min}$ for every state $y$ and control input $\ctrldum$.
In all, the optimization problem addressed in this paper is
\begin{subequations}\label{eq:trajopt}
\begin{align}
  \min_{\state,\, \ctrl} \ \
    & \int_0^{\thoriz} \runcost\bigl(\state(t), \ctrl(t)\bigr) \, dt
      \label{eq:cost} \\
  \text{s.t.} \ \
    & \dot{\state}(t) = \drift\bigl(\state(t)\bigr) + \cdist\bigl(\state(t)\bigr)\,\ctrl(t),
      \label{eq:dyn_constraint} \\
    & \con_a\bigl(\state(t),\ctrl(t)\bigr) = 0, \quad a\in\decleq,
      \label{eq:path_constraint} \\
    & \con_a\bigl(\state(t),\ctrl(t)\bigr) \leq 0, \quad a \in \declineq,
      \label{eq:path_constraint_ineq} \\
    & \state(0) = \Xzero, \quad \state(\thoriz) = \Xf,
      \label{eq:bc}
\end{align}
\end{subequations}
where the dynamics and input-dependent constraints hold almost everywhere on $[0,\thoriz]$ and state-only constraints hold at every time.

The candidate trajectories of~\eqref{eq:trajopt} are the continuously differentiable curves that satisfy the declared boundary conditions,
\begin{equation}\label{eq:trajspace}
  \trajspace \defeq \bigl\{ \state \in C^1\bigl([0, \thoriz] \to \R^{\nx}\bigr) : \text{\eqref{eq:bc} holds} \bigr\},
\end{equation}
and the minimization in~\eqref{eq:trajopt} is posed over $\state \in \trajspace$ with $\ctrl$ measurable, following~\cite{liu2019aghf}.
A trajectory $\state \in \trajspace$ is \emph{dynamically admissible} if there exists a measurable control $\ctrl$ such that~\eqref{eq:affine_sys} holds for almost every $t \in [0, \thoriz]$.
The dynamically admissible subset is
\begin{equation}\label{eq:admset}
  \admset \defeq \bigl\{ \state \in \trajspace : \state \text{ is dynamically admissible} \bigr\}.
\end{equation}

We make the following assumptions about the problem formulation:
\begin{assum}[Regularity of the dynamics]\label{assum:regularity}
  The maps $\drift$ and $\cdist$ are at least twice continuously differentiable and Lipschitz with constants $\lipdrift$ and $\lipdist$, respectively, and $\cdist(y)$ has rank $\na$ for every $y \in \R^{\nx}$.
\end{assum}

\begin{assum}[Existence of a dynamically admissible trajectory]\label{assum:feasibility}
There exists a trajectory satisfying the dynamics and the prescribed endpoint conditions~\eqref{eq:bc}.
\end{assum}

\begin{assum}[Regularity of the cost and constraints]
\label{assum:con_regularity}
The running cost $\runcost$ is twice continuously differentiable
in its state and control arguments. 
Each path constraint $\con_a$ is piecewise twice continuously differentiable in those arguments.
\end{assum}
\noindent  For collision constraints, different pieces can correspond to different nearest obstacle points. 
At a transition between pieces, the gradient or Hessian may fail to exist. 

\begin{assum}[Coercive cost]\label{assum:coercive}
  There exist $\coa > 0$ and $\cob \geq 0$ such that $\runcost(y, \ctrldum) \geq \coa \norm{\ctrldum}^{2} - \cob$ for every $y \in \R^{\nx}$ and $\ctrldum \in \R^{\na}$.
\end{assum}
Assumptions~\ref{assum:regularity}--\ref{assum:con_regularity} are the standing assumptions for the problem.
Assumption~\ref{assum:coercive} is used only for the uniform
realization bound in Sec.~\ref{sec:heatflow} and its consequences.
It lets us bound the energy of the extracted control from an
upper bound on the action.

\section{The Affine Geometric Heat Flow}
\label{sec:heatflow}

This section describes the Affine Geometric Heat Flow (AGHF), which is a partial differential equation that decreases an action functional during its evolution.
The AGHF PDE satisfies two important properties.
First, the action functional always decreases along its flow.
Second, one can bound the difference between a candidate curve extracted from a solution to the AGHF and the motion generated by its extracted controls.
This section then describes how to discretize the action using the Hermite--Simpson scheme and define a gradient flow over the resulting node states.
This flow forms the basis of the solver presented in Sec.~\ref{sec:method}.

\subsection{The Affine Geometric Heat Flow}
\label{sec:aghf}

Choose a twice continuously differentiable map $\cdistc : \R^{\nx} \to \R^{\nx \times (\nx-\na)}$ whose columns form an orthonormal basis of $\ker(\cdist(y)^\top)$.
Under Assumption~\ref{assum:regularity}, such a choice exists globally on $\R^{\nx}$~\cite[Thm.~2.2.1]{biagi2017}.
The matrix
\begin{equation}\label{eq:frame}
  \cframe(y) \defeq
  \bigl(\, \cdistc(y) \mid \cdist(y) \,\bigr)
  \in \R^{\nx \times \nx}
\end{equation}
is therefore invertible for every $y \in \R^{\nx}$.
The orthonormality of the columns of $\cdistc(y)$ also ensures a uniform bound
$\norm{\cdistc(y)} \leq \fcbound$.
Define the maps $\etac : \R^{\nx} \times \R^{\nx} \to \R^{\nx - \na}$ and $\etau : \R^{\nx} \times \R^{\nx} \to \R^{\na}$ by
\begin{equation}\label{eq:frame_decomp}
  \begin{pmatrix} \etac(y, w) \\ \etau(y, w) \end{pmatrix}
    \defeq \cframe(y)^{-1} \bigl( w - \drift(y) \bigr),
\end{equation}
so that $w - \drift(y) = \cdistc(y)\,\etac(y, w) + \cdist(y)\,\etau(y, w)$.
Throughout this paper, $y$ and $w$ are points in $\R^{\nx}$ that stand for a state and its time derivative rather than trajectories.
$\etau$ is the part of the mismatch some control can produce, and $\etac$ is the part no control can produce.
The \emph{extracted control} of a trajectory $\state$ is
\begin{equation}\label{eq:extraction}
  \ctrl(t) \defeq \etau\bigl(\state(t), \dot{\state}(t)\bigr).
\end{equation}

The \emph{AGHF Lagrangian} couples the running cost of~\eqref{eq:cost} to a $\kaghf$-weighted penalty on the unproducible mismatch: it is the function $\Lagr : \R^{\nx} \times \R^{\nx} \to \R$,
\begin{equation}\label{eq:aghf_lagrangian_general}
  \Lagr(y, w)
    \defeq \kaghf \norm{\etac(y, w)}^{2}
    + \runcost\bigl(y,\, \etau(y, w)\bigr).
\end{equation}
If $\state \in \admset$ with control $\ctrl$, then $\etac(\state(t), \dot{\state}(t)) = 0$ and $\etau(\state(t), \dot{\state}(t)) = \ctrl(t)$ for almost every $t$, so along dynamically admissible trajectories the Lagrangian reduces to the running cost of (OCP).
Away from the admissible set, the AGHF Lagrangian adds $\kaghf$ times the squared unproducible mismatch.
The \emph{AGHF Action} of a trajectory is
\begin{equation}\label{eq:action}
  \action[\state] \defeq \int_0^{\thoriz} \Lagr\bigl(\state(t), \dot{\state}(t)\bigr) \, dt.
\end{equation}
Consider a family of trajectories $\state_{\homotopy} \in \trajspace$ indexed by a \emph{homotopy time} $\homotopy \geq 0$.
The \emph{Affine Geometric Heat Flow} is the gradient flow of $\action$ on $\trajspace$:
\begin{equation}\label{eq:aghf_pde}
  \frac{\partial \state_{\homotopy}}{\partial \homotopy}(t)
    = -\ELop[\state_{\homotopy}](t),
  \qquad \state_{0} = \state_{\mathrm{init}},
\end{equation}
where $\state_{\mathrm{init}} \in \trajspace$ is an initial guess and the gradient is taken with respect to the inner product of $L^{2}([0, \thoriz])$.
One can prove that the action decreases along this flow:
\begin{lem}[Action Descent; cf.~{\cite[Lem.~4]{blaze2025}}, {\cite[Lem.~1]{liu2019aghf}}]\label{lem:aghf_descent}
  Let Assumptions~\ref{assum:regularity} and~\ref{assum:con_regularity} hold.
  Along any sufficiently regular solution $\state_{\homotopy}$ of~\eqref{eq:aghf_pde}, the action $\action[\state_{\homotopy}]$ is non-increasing on the interval of existence. I
  ts derivative vanishes exactly when $\state_{\homotopy}$ is stationary under fixed-endpoint variations.
\end{lem}

Given a candidate curve $\state$, let $\intpath$ be the trajectory obtained by applying its extracted control to the dynamics from the same initial state, $\intpath(0)=\state(0)$. 
We call $\intpath$ the integrated path. 
The following lemma bounds the maximum distance between the two paths over $[0,\thoriz]$ in terms of the curve's dynamics mismatch and control energy.
\begin{lem}[Curve-wise realization]\label{lem:realization}
  Let Assumption~\ref{assum:regularity} hold.
  Let $\state \in \trajspace$ satisfy
  $\int_0^{\thoriz} \norm{\etac(\state(t), \dot{\state}(t))}^2 dt \leq \mismen$
  and
  $\int_0^{\thoriz} \norm{\etau(\state(t), \dot{\state}(t))}^2 dt \leq \ctrlen$.
  Then for all $ t \in [0, \thoriz]$ its integrated path satisfies
  \begin{equation}\label{eq:realization_bound}
    \norm{\intpath(t) - \state(t)}
      \leq \fcbound \sqrt{3 \thoriz \mismen}\;
        e^{\frac{3\thoriz}{2} ( \lipdrift^{2} \thoriz + \lipdist^{2} \ctrlen )}.
  \end{equation}
\end{lem}

For every $\state\in\trajspace$, the mismatch and extracted control are continuous on $[0,\thoriz]$, so both energies in Lemma~\ref{lem:realization} are finite. 
The bound therefore applies to any candidate curve, regardless of how it was computed.
If the running cost is coercive, a common upper bound on the action also bounds these energies across curves. 
The following theorem uses this fact to show how the realization error depends on the penalty $\kaghf$.
\begin{thm}[Uniform realization; extends {\cite[Thm.~1]{liu2019aghf}}, {\cite[Thm.~7]{blaze2025}}]\label{thm:bellabbas}
  Let Assumptions~\ref{assum:regularity}, \ref{assum:feasibility}, and~\ref{assum:coercive} hold.
  Fix $\state^{*} \in \admset$ with control $\ctrl^{*}$ and finite cost, choose any
  $\actbound > \int_0^{\thoriz} \runcost(\state^{*}(t), \ctrl^{*}(t))\,dt$,
  and set $\uenergy \defeq (\actbound + \cob \thoriz)/\coa$.
  For $\kaghf > 0$ define $\basin_{\kaghf} \defeq \{ \state \in \trajspace : \action[\state] < \actbound \}$.
  Then:
  \begin{enumerate}
    \item $\basin_{\kaghf}$ is open, contains $\state^{*}$, and is invariant along every sufficiently regular solution of~\eqref{eq:aghf_pde} on its interval of existence; and
    \item every $\state \in \basin_{\kaghf}$ satisfies the hypotheses of Lemma~\ref{lem:realization} with $\mismen = (\actbound + \cob \thoriz)/\kaghf$ and $\ctrlen = \uenergy$, so for all $t \in [0,T]$, its integrated path satisfies:
    \begin{multline}\label{eq:aghf_bound}
      \norm{\intpath(t) - \state(t)}
        \leq \fcbound \sqrt{\frac{3 \thoriz (\actbound + \cob \thoriz)}{\kaghf}} \\
        \times\, e^{\frac{3\thoriz}{2} ( \lipdrift^{2} \thoriz + \lipdist^{2} \uenergy )}.
    \end{multline}
  \end{enumerate}
\end{thm}
\noindent The proofs of Lemmas~\ref{lem:aghf_descent} and~\ref{lem:realization} and Theorem~\ref{thm:bellabbas} appear in Appendix~\ref{app:proofs}.
For a fixed action bound $\actbound$, the right-hand side of the estimate is $O(\kaghf^{-1/2})$ uniformly over the corresponding sublevel set. 
Because each candidate ends at the prescribed goal, the same estimate bounds the goal error of its integrated path.

\subsection{Hermite--Simpson Discretization}
\label{sec:hs}

Introduce $\Nseg + 1$ equally spaced nodes $t_{\nodeidx} = \nodeidx\,\hnode$ for $\nodeidx = 0, \ldots, \Nseg$ with spacing $\hnode = \thoriz / \Nseg$, and let $\state_{\nodeidx}$ denote the state at node $i$ 
The node array is arranged in increasing forward-time: $\state_0 = \Xzero$ is the physical start and $\state_{\Nseg} = \Xf$ is the goal.
The decision vector stacks the interior node states,
\begin{equation}\label{eq:decision_vector}
  \dec \defeq (\state_1, \ldots, \state_{\Nseg - 1}) \in \R^{\dimz},
  \qquad \dimz = (\Nseg - 1)\,\nx.
\end{equation}

Node derivatives are closed in terms of the node states by central differences in the interior:
\begin{equation}\label{eq:fd_closure}
  \dot{\state}_{\nodeidx} = \frac{\state_{\nodeidx+1} - \state_{\nodeidx-1}}{2\hnode}
  \qquad (0 < \nodeidx < \Nseg),
\end{equation}
and by the one-sided differences $\dot{\state}_0 = (\state_1 - \state_0)/\hnode$ and $\dot{\state}_{\Nseg} = (\state_{\Nseg} - \state_{\Nseg-1})/\hnode$ at the endpoints.
On each segment the cubic Hermite interpolant through $(\state_{\nodeidx}, \dot{\state}_{\nodeidx}, \state_{\nodeidx+1}, \dot{\state}_{\nodeidx+1})$ determines the midpoint state and derivative:
\begin{align}
  \state_{\nodeidx + 1/2}
    &= \half\bigl(\state_{\nodeidx} + \state_{\nodeidx+1}\bigr)
     + \frac{\hnode}{8}\bigl(\dot{\state}_{\nodeidx} - \dot{\state}_{\nodeidx+1}\bigr),
    \label{eq:hs_midpoint} \\
  \dot{\state}_{\nodeidx + 1/2}
    &= \frac{3}{2\hnode}\bigl(\state_{\nodeidx+1} - \state_{\nodeidx}\bigr)
     - \frac{1}{4}\bigl(\dot{\state}_{\nodeidx} + \dot{\state}_{\nodeidx+1}\bigr).
    \label{eq:hs_midpoint_deriv}
\end{align}
Writing $\Lagr_{\nodeidx} \defeq \Lagr(\state_{\nodeidx}, \dot{\state}_{\nodeidx})$ and $\Lagr_{\nodeidx+1/2} \defeq \Lagr(\state_{\nodeidx+1/2}, \dot{\state}_{\nodeidx+1/2})$, the Hermite--Simpson discretization of the AGHF Action~\eqref{eq:action} applies Simpson quadrature to each segment:
\begin{equation}\label{eq:hs_action}
  \action(\dec) = \sum_{\nodeidx=0}^{\Nseg-1} \frac{\hnode}{6}
    \Bigl( \Lagr_{\nodeidx} + 4\, \Lagr_{\nodeidx+1/2} + \Lagr_{\nodeidx+1} \Bigr).
\end{equation}

Through the closures~\eqref{eq:fd_closure}--\eqref{eq:hs_midpoint_deriv}, the Simpson summand of segment $\nodeidx$ depends only on the four node states $\state_{\nodeidx-1}, \ldots, \state_{\nodeidx+2}$, and on each segment the Hermite interpolant is an explicit linear function of those four states.
Sec.~\ref{sec:method} builds on both facts.

\subsection{Discretized AGHF as a Gradient Flow}
\label{sec:gradflow}

The discretized action defines a gradient flow on $\R^{\dimz}$:
\begin{equation}\label{eq:disc_flow}
  \dec'(\homotopy)=-\nabla\action(\dec(\homotopy)),
  \qquad \dec(0)=\dec_{\mathrm{init}}.
\end{equation}
Along this flow, the action decreases at rate $\|\nabla\action(\dec(\homotopy))\|^2$.
A lower bound on the action therefore gives a bound on the virtual time needed to reach a prescribed gradient tolerance.
The number of numerical steps also depends on how the solver chooses its step sizes. 
Existing AGHF solvers integrate their discretized heat-flow equations with step sizes chosen to control local integration error~\cite{phlame2025}.
Section~\ref{sec:method} instead chooses the proximal step size
from the gradient norm and constraint violations.
When their joint residual is small, the schedule permits larger
steps. 
Under the conditions of Theorem~\ref{thm:primal}, these steps reduce the gradient norm superlinearly until the requested tolerance is reached.

\section{Methodology}
\label{sec:method}

Section~\ref{sec:heatflow} defines a gradient flow for the unconstrained discretized action. 
This formulation leaves two questions open.
First, how many numerical steps are needed to reach a prescribed stationary tolerance?
Second, how should all constraints except for the dynamics one in \eqref{eq:trajopt} be handled?
This section addresses these questions.
In particular, it formulates an augmented-Lagrangian constraint formulation and shows that for each fixed augmented-Lagrangian subproblem, we bound the number of proximal steps needed to reach the prescribed stationarity tolerance.

\subsection{Discretized Problem and Constraint Formulation}
\label{sec:algorithm}

\subsubsection{Discretized Problem}

We begin by constructing a discretized representation of \eqref{eq:trajopt}.
To do this, we can first discretize the AGHF Action~\eqref{eq:action} using the Hermite--Simpson scheme of Sec.~\ref{sec:hs} and then evaluate the constraints in~\eqref{eq:trajopt} at the nodes at selected intermediate times. 
To describe this process, let $\interp{t}{\dec}$ denote the Hermite interpolant evaluated at time $t$.
Each intermediate state depends on at most four neighboring node states, so these additional samples require no new decision variables.

Each sampled constraint has an index $r$ that identifies an original constraint $a(r)\in\declset$ and a sample time $\tau_r$. 
Write $\state_{\dec}(t)=\interp{t}{\dec}$ for the Hermite interpolant. 
Its extracted control at time $t$ is $\ctrl_{\dec}(t)=\etau(\state_{\dec}(t),\dot{\state}_{\dec}(t))$.
The sampled constraint is
\begin{equation}\label{eq:row}
  \row_r(\dec)
  \defeq
  \con_{a(r)}\bigl(\state_{\dec}(\tau_r),
                   \ctrl_{\dec}(\tau_r)\bigr).
\end{equation}
The sampled state and its time derivative are affine functions of
$\dec$. 
The control extraction map $\etau$ is $C^2$ by Assumption~\ref{assum:regularity} and the construction
of~\eqref{eq:frame}. 
Thus each sampled constraint $\row_r$ is $C^2$ wherever its original constraint is $C^2$ at the sampled
state and control.
Let $D\subseteq\R^{\dimz}$ denote an open set on which all sampled
constraints and any additional objective terms are continuously
differentiable with locally Lipschitz gradients.

Let $\eqrows$ and $\ineqrows$ collect the indices of the sampled equality and inequality constraints, respectively.
The resulting finite-dimensional problem is
\begin{subequations}\label{eq:disc_problem}
\begin{align}
  \min_{\dec \in \R^{\dimz}} \quad
    & \action(\dec)
      \label{eq:disc_cost} \\
  \text{s.t.} \quad
    & \row_r(\dec) = 0 \quad (r \in \eqrows),
      \label{eq:disc_eq} \\
    & \row_r(\dec) \leq 0 \quad (r \in \ineqrows).
      \label{eq:disc_ineq}
\end{align}
\end{subequations}
Here, $\action$ is the discretized action~\eqref{eq:hs_action}.
The boundary conditions~\eqref{eq:bc} are built into the decision vector~\eqref{eq:decision_vector}.

We group the sampled constraints into \emph{constraint families} $\famidx \in \famset$, so that penalty weights and assess feasibility tolerances can be adjusted separately for different constraint types.
Each family has a penalty weight $\pen_{\famidx}>0$ and a feasibility tolerance $\famtol$.
Families containing inequalities also have a smoothing parameter $\sharpness_{\famidx}>0$, used in the augmented Lagrangian below.
The families used in this paper are described in Sec.~\ref{sec:constraints}.
Let $\eqrows_{\famidx}$ and $\ineqrows_{\famidx}$ contain the equality and inequality constraint indices in family $\famidx$.
For a scalar $v$, define its positive part as $\proj{v} \defeq \max\{v,0\}$.
We measure each family's total squared violation and maximum constraint residual by
\begin{align}
  \famviol_{\famidx}(\dec)
    &\defeq
      \sum_{r \in \eqrows_{\famidx}} \row_r(\dec)^2
      + \sum_{r \in \ineqrows_{\famidx}}
          \proj{\row_r(\dec)}^2,
      \label{eq:famviol} \\
  \famfeas_{\famidx}(\dec)
    &\defeq \max\Bigl\{
      \max_{r \in \eqrows_{\famidx}} \abs{\row_r(\dec)},\
      \max_{r \in \ineqrows_{\famidx}} \row_r(\dec)
      \Bigr\},
      \label{eq:famfeas}
\end{align}
where an empty maximum is $-\infty$.
Family $\famidx$ is \emph{feasible to tolerance} at $\dec$ if $\famfeas_{\famidx}(\dec) \leq \famtol$, where $\famtol$ is its feasibility tolerance.

\subsubsection{Augmented Lagrangian}
\label{sec:al}

The sampled constraints of~\eqref{eq:disc_problem} are enforced through an augmented Lagrangian that treats equality, $\eqrows$, and inequality, $\ineqrows$, constraints differently.
For readability, we write the formulation and multiplier update using a common penalty weight $\pen$ and smoothing parameter $\sharpness$.
With multipliers $\mult \in \R^{\ncon}$, the augmented Lagrangian is
\begin{multline}\label{eq:al}
  \ALrho(\dec, \mult)
    \defeq \action(\dec)
    + \!\sum_{r \in \eqrows}\! \Bigl( \mult_r\, \row_r(\dec) + \frac{\pen}{2}\, \row_r(\dec)^2 \Bigr) \\
    + \!\sum_{r \in \ineqrows}\! \frac{1}{2\pen} \Bigl( \softplus{\mult_r + \pen\, \row_r(\dec)}{\sharpness}^2 - \mult_r^2 \Bigr),
\end{multline}
where the softplus
\begin{equation}\label{eq:softplus}
  \softplus{x}{\sharpness} \defeq \frac{1}{\sharpness} \log\bigl(1 + e^{\sharpness x}\bigr).
\end{equation}
The softplus converges to the positive part $\proj{x}$ as $\sharpness\to\infty$. 
Using $\proj{x}$ in place of the softplus
in~\eqref{eq:al} gives the classical Powell--Hestenes--Rockafellar
augmented Lagrangian~\cite{rockafellar1976,bertsekas1982,birgin2014}.
We use the softplus because $\proj{x}^2$ has no second derivative
at zero. 
Smoothing this term lets us compute the Hessian wherever the sampled constraints are twice differentiable. 
The inequality multiplier update still uses the exact projection. Theorem~\ref{thm:outer} analyzes this combination and gives conditions for stationarity of the smoothed subproblems and satisfaction of the sampled constraints.

Note, each family of sampled constraints $\famidx$ in \eqref{eq:al} is allowed to have its own $\pen_{\famidx}$ and $\sharpness_{\famidx}$ in place of $\pen$ and $\sharpness$.
For simplicity, we keep writing $\ALrho$ for the resulting function.
After each approximate primal minimization, the multipliers are updated by:
\begin{align}
  \mult_r^{+} &= \mult_r + \pen\, \row_r(\dec)
    && r \in \eqrows,
    \label{eq:dual_eq} \\
  \mult_r^{+} &= \proj{\mult_r + \pen\, \row_r(\dec)}
    && r \in \ineqrows.
    \label{eq:dual_ineq}
\end{align}
\noindent  The solver alternates between approximately minimizing the augmented Lagrangian over $\dec$ and updating the multipliers and penalty weights.
The next subsection develops the primal minimization with the multipliers, penalties, and smoothing parameters held fixed.

\subsection{Finite-Time Primal Step}
\label{sec:primal}

The rule to select the proximal step size in Algorithm \ref{alg:flint} is motivated by the theory of finite time stability.
This subsection illustrates how to utilize this theory to bound the number of steps needed to reach a prescribed stationarity tolerance.
Throughout this subsection, the multipliers, penalty weights, and smoothing parameters are fixed, and $\genfun(\dec)\defeq\ALrho(\dec,\mult)$ denotes the augmented Lagrangian as a function of the decision vector alone.

\subsubsection{Finite-Time Stability and the Rescaled Flow}

Finite-time stability provides conditions under which a continuous flow reaches an equilibrium in finite time.
We use the theory of finite-time stability to motivate the step-size rule.

\begin{defn}\label{defn:fts}
  Consider $\dot{x} = f(x)$ on $\R^n$ with continuous $f$ and $f(0) = 0$.
  The origin is
  \begin{enumerate}
    \item \emph{asymptotically stable} if it is Lyapunov stable and all trajectories starting in a neighborhood of the origin converge to it as $t \to \infty$;
    \item \emph{finite-time stable} if it is asymptotically stable and there exists a settling-time function $\settle : U\setminus\{0\} \to (0, \infty)$ such that $x(t) = 0$ for all $t \geq \settle(x(0))$ for a neighborhood $U$ of the origin.
  \end{enumerate}
\end{defn}

\begin{thm}[Bhat--Bernstein~\cite{bhat2000}]\label{thm:bhat}
  Suppose the system in Definition~\ref{defn:fts} admits a continuously differentiable, positive-definite function $\lyap : \R^n \to \R_{\geq 0}$ and constants $\lyapc > 0$, $\lyapexp \in (0, 1)$ such that
  \begin{equation}\label{eq:bhat}
    \dot{\lyap}(x) \leq -\lyapc \, \lyap(x)^{\lyapexp}
  \end{equation}
  along trajectories in a neighborhood of the origin.
  Then the origin is finite-time stable and sufficiently nearby initial points satisfy
  \begin{equation}\label{eq:settling}
    \settle(x(0)) \leq \frac{\lyap(x(0))^{1-\lyapexp}}{\lyapc\,(1-\lyapexp)}.
  \end{equation}
\end{thm}

To connect~\eqref{eq:bhat} to optimization, consider the gradient flow $\dot z=-\nabla\genfun(z)$.
For a stationary point $\bar z$, define the objective gap $\lyap(z)=\genfun(z)-\genfun(\bar z)$.
Along this flow, the chain rule gives $\dot{\lyap} = -\norm{\nabla\genfun(z)}^2$.
To express this decrease in terms of the objective gap, as in~\eqref{eq:bhat}, we need a lower bound on $\norm{\nabla\genfun(z)}$ in terms of $\lyap(z)$.
The Kurdyka--\L{}ojasiewicz (KL) inequality provides this bound.
\begin{defn}[KL inequality]\label{defn:kl}
A continuously differentiable function $\genfun:D\to\R$, with $D\subseteq\R^{\dimz}$ open, satisfies the \emph{KL inequality} at a stationary point $\bar z$ with exponent $\klexp\in[0,1)$ and modulus $\klmod>0$ if there is a neighborhood $U\subseteq D$ of $\bar z$ such that
\begin{equation}\label{eq:kl}
  \bigl(\genfun(z)-\genfun(\bar z)\bigr)^{\klexp}
  \leq \klmod\norm{\nabla\genfun(z)}
\end{equation}
for every $z\in U$ with $\genfun(z)>\genfun(\bar z)$.
\end{defn}
\noindent For $\klexp\in(0,1)$, the KL inequality gives $\dot{\lyap}\leq-\klmod^{-2}\lyap^{2\klexp}$ along the gradient flow wherever the objective gap
is positive.
This satisfies the finite-time decay condition in~\eqref{eq:bhat} only when $0<\klexp<\half$.
To obtain an exponent below one for every $\klexp\in(0,1)$, we rescale the gradient by $\norm{\nabla\genfun}^{-\rescale}$.
This preserves the gradient path while changing the decay exponent to $\klexp(2-\rescale)$, which lies in $(0,1)$ for a suitable choice of $\rescale$.
The following lemma gives the conditions under which this rescaling yields finite-time arrival at a stationary point.

\begin{lem}[Finite-time convergence of the rescaled flow]\label{lem:rescaled}
Let $\genfun:D\to\R$ be continuously differentiable with locally Lipschitz gradient on an open set $D$.
Consider a maximal nonstationary solution $z:[0,\settle)\to D$ of
\begin{equation}\label{eq:scaled_flow}
  \frac{dz}{d\homotopy}
  =
  -\norm{\nabla\genfun(z)}^{-\rescale}
   \nabla\genfun(z),
  \qquad 1\leq\rescale<2.
\end{equation}
Suppose the trajectory remains in a compact set $K\subset D$, and $\genfun$ satisfies the KL inequality at every stationary point in $K$, with exponents that may depend on the point.
Then $\settle<\infty$ and $z(\homotopy)\to z_*$ as $\homotopy\uparrow\settle$, where $\nabla\genfun(z_*)=0$.

Let $\klexp_*\in(0,1)$ and $\klmod>0$ be a KL exponent and modulus at $z_*$, and set $\lyap(\homotopy) \defeq\genfun(z(\homotopy))-\genfun(z_*)$ and $\lyapexp\defeq\klexp_*(2-\rescale)\in(0,1)$.
For any $\homotopy_0$ such that this KL inequality holds along the remaining trajectory,
\begin{equation}\label{eq:rescaled_remaining_time}
  \settle-\homotopy_0
  \leq
  \frac{\klmod^{2-\rescale}
        \lyap(\homotopy_0)^{1-\lyapexp}}
       {1-\lyapexp}.
\end{equation}
Holding the trajectory at $z_*$ after arrival gives an absolutely continuous solution satisfying \eqref{eq:scaled_flow} almost everywhere, with
the vector field defined as zero at stationary points.
\end{lem}

\begin{proof}
Positive rescaling only changes the speed along a gradient path.
Compactness, maximality, and local Lipschitz continuity ensure that the corresponding unscaled gradient trajectory exists for all forward time.
The local KL finite-length argument in~\cite[proof of Thm.~4.5 and Rem.~4.8]{bolte2007} then gives finite path length and convergence to a stationary point. 

Eventually, the trajectory remains in a KL neighborhood of the stationary point.
There,
\begin{equation}\label{eq:scaled_decay}
  \dot{\lyap}
  =
  -\norm{\nabla\genfun(z)}^{2-\rescale}
  \leq
  -\klmod^{-(2-\rescale)}\lyap^{\lyapexp}.
\end{equation}
Because $1\leq\rescale<2$, $\lyapexp=\klexp_*(2-\rescale)\in(0,1)$.
Integrating $ \frac{d}{d\homotopy}\lyap^{1-\lyapexp} \leq -(1-\lyapexp)\klmod^{-(2-\rescale)}$
from $\homotopy_0$ and using $\lyap\geq0$ gives~\eqref{eq:rescaled_remaining_time}
and $\settle<\infty$.
Finite path length ensures that the stopped extension is absolutely continuous.
\end{proof}

Lemma~\ref{lem:rescaled} shows how rescaling a gradient flow can produce finite-time arrival at a stationary point.
In particular, the rescaling factor $\norm{\nabla\genfun}^{-\rescale}$ grows as the gradient shrinks, counteracting the slowdown of the unscaled gradient flow.
The next subsection develops an implicit update based on this idea and expresses each update as an optimization problem.
We then bound the number of updates needed to reach a prescribed stationarity tolerance by analyzing the discrete iterates directly.

\subsubsection{From the Gradient Flow to the Proximal Step}
The constrained counterpart of the discrete flow~\eqref{eq:disc_flow} is the gradient flow of the augmented Lagrangian,
\begin{equation}\label{eq:al_flow}
  \dec'(\homotopy) = -\nabla \genfun\bigl(\dec(\homotopy)\bigr). 
\end{equation}
Integrating~\eqref{eq:al_flow} forward in $\homotopy$ is how a method-of-lines solver would work \cite{phlame2025}.
However, this only converges asymptotically.

To address this challenge, we numerically simulate the gradient flow by applying an implicit Euler step and then describe how to solve this implicit equation using an optimization problem. 
From the current iterate $\pit$, an exact implicit Euler step of size $\prox>0$ satisfies
\begin{equation}\label{eq:implicit_euler}
  \pit^{+}
  = \pit-\prox\,\nabla\genfun(\pit^{+}).
\end{equation}
To compute the implicit step, we minimize the objective together with a quadratic penalty on movement from the current iterate, which gives the \emph{proximal subproblem} \cite{rockafellar1976}:
\begin{equation}\label{eq:proxsub}
  \proxsub(\dec)
  \defeq
  \genfun(\dec)
  +\frac{1}{2\prox}\norm{\dec-\pit}^{2}.
\end{equation}
With $\pit$ and $\prox$ fixed, its gradient is
\begin{equation}
  \nabla\proxsub(\dec)
  =
  \nabla\genfun(\dec)
  +\frac{1}{\prox}(\dec-\pit).
\end{equation}
Setting this gradient to zero and solving for $z$ and rearranging recovers the implicit Euler equation~\eqref{eq:implicit_euler}.
Thus, minimizing the proximal objective provides a way to compute the implicit step.

Since $\proxsub(\pit)=\genfun(\pit)$, any returned point satisfying $\proxsub(\pit^{+})\leq\proxsub(\pit)$ obeys the \emph{proximal descent inequality}
\begin{equation}\label{eq:prox_descent}
  \genfun(\pit^{+})
  +\frac{1}{2\prox}\norm{\pit^{+}-\pit}^{2}
  \leq\genfun(\pit).
\end{equation}
This holds for every $\prox>0$.
We use this inequality in the discrete convergence analysis below.

To connect this update to the rescaled flow~\eqref{eq:scaled_flow}, evaluate its rescaling factor at the current iterate and choose
\begin{equation}\label{eq:prox_rescaled}
  \prox
  = \schedscale\,
    \norm{\nabla\genfun(\pit)}^{-\rescale},
\end{equation}
where $\schedscale>0$ and $\nabla\genfun(\pit)\neq0$.
Together with~\eqref{eq:implicit_euler}, this holds the scalar rescaling factor fixed at $\pit$ while evaluating the gradient implicitly at $\pit^{+}$.
The step size therefore grows as the current gradient shrinks.
The next subsubsection generalizes this rule to the residual-based schedule used by \methodname{}.

\subsubsection{Proximal Schedule}

The step-size rule used by \methodname{} extends \eqref{eq:prox_rescaled} to account for both stationarity and constraint violation.
With the augmented-Lagrangian parameters fixed, define the \emph{joint residual}
\begin{equation}\label{eq:jres}
  r(\dec,\mult)^2
  \defeq
  \norm{\nabla_{\dec}\ALrho(\dec,\mult)}^2
  + \sum_{\famidx\in\famset}
      \pen_{\famidx}^{2}\,
      \famviol_{\famidx}(\dec),
\end{equation}
where $\famviol_{\famidx}$ is the squared constraint violation of family $\famidx$, defined in~\eqref{eq:famviol}.
By construction, $r(\dec,\mult)=0$ if and only if all sampled constraints are satisfied and $\nabla_{\dec}\ALrho(\dec,\mult)=0$.
Thus, a zero joint residual certifies that $\dec$ is stationary for the smoothed primal subproblem and satisfies all sampled constraints. 
Proposition~\ref{prop:certificate} shows that complementary slackness also holds if the multiplier update leaves $\mult$ unchanged.
When every family has zero violation, the residual reduces to $\norm{\nabla\genfun(\dec)}$.
The joint residual determines the step size.
The stopping test for the fixed subproblem uses $\norm{\nabla\genfun}$ alone, because a stationary point of that subproblem may still violate the original constraints.

Let $\inidx$ index the proximal iterates and set $\jresj=r(\pit_{\inidx},\mult)$.
The step size is
\begin{equation}\label{eq:schedule}
  \proxj
  = \schedscale \Bigl(
      \schedcone\,
      (\jresj^2+\schedfloor^2)^{-\zetaone}
      + \schedctwo\,
      (\jresj^2+\schedfloor^2)^{-\zetatwo}
    \Bigr),
\end{equation}
where $\schedscale,\schedcone,\schedctwo>0$, $\schedfloor\geq0$, and
\begin{equation}\label{eq:zeta}
  \zetaone=\frac{\nuone-2}{\nuone-1},
  \qquad
  \zetatwo=\frac{\nutwo-2}{\nutwo-1},
  \qquad
  \nuone>2>\nutwo>1.
\end{equation}
Thus $\zetaone\in(0,1)$ and $\zetatwo<0$.
The first term increases as the residual decreases.
When constraint violation vanishes and $\schedfloor=0$, it has the form of~\eqref{eq:prox_rescaled} with $\rescale=2\zetaone$.
Choosing $\nuone\geq3$ gives $\rescale\in[1,2)$, as in Lemma~\ref{lem:rescaled}.
The second term has a positive power, $-\zetatwo$, so it increases as the residual grows.
Combining terms for small and large residuals is motivated by fixed-time stability constructions~\cite{polyakov2012,garg2021}. 
A positive $\schedfloor$ keeps the first term finite at zero residual.
If $\schedfloor=0$, a zero residual already satisfies the primal stopping test, so the schedule is not evaluated there.

\subsubsection{Solving the Step by Newton's Method}

At proximal iterate $\pit_{\inidx}$, \methodname{} approximately minimizes~\eqref{eq:proxsub} with center $\pit_{\inidx}$ and step size $\proxj$.
Starting from the Newton iterate $w = \pit_{\inidx}$, the direction $\ndir$ solves
\begin{equation}\label{eq:newton_system}
  \Bigl(\nabla^2 \genfun(w) + \proxj^{-1} I\Bigr)\ndir
  = -\nabla\proxsub(w).
\end{equation}
On each smooth piece, the Newton system uses the exact Hessians
of the action and sampled constraints. 
At a switch where a constraint has no classical Hessian, the Hessian of the selected piece supplies the local quadratic model.
The proximal term adds a diagonal shift, preserving the block-banded structure and any border terms for coupled endpoints (Sec.~\ref{sec:impl_linalg}).

The computed direction is checked for descent, with $-\nabla\proxsub(w)$ used as a fallback.
Backtracking selects a step length $\lsstep \in \{1,\tfrac12,\tfrac14,\ldots\}$ satisfying the Armijo condition
\begin{equation}\label{eq:armijo}
  \proxsub(w+\lsstep\ndir)
  \leq \proxsub(w)
     + \armijo\,\lsstep\,\nabla\proxsub(w)\tran\ndir,
\end{equation}
where $\armijo\in(0,1)$.
Each accepted Newton step decreases the proximal objective.
Since the Newton solve starts at $\pit_{\inidx}$, its last iterate satisfies the descent inequality~\eqref{eq:prox_descent}.

\subsubsection{Convergence Guarantees}

The following theorem bounds the number of proximal updates needed to reach a prescribed stationarity tolerance and identifies conditions for accelerated convergence.

\begin{thm}[Stationarity and accelerated convergence]
\label{thm:primal}
Fix the multipliers and positive penalty and smoothing parameters, and write $\genfun(\dec)=\ALrho(\dec,\mult)$.
Let $\pit_0,\pit_1,\ldots$ be the proximal iterates computed by the Newton procedure above, using the schedule~\eqref{eq:schedule}, on the open domain $D$ defined after \eqref{eq:row}.

Assume each returned update satisfies, for a fixed $\kappa_{\mathrm{in}}\in[0,1)$,
\begin{align}
  e_{\inidx}
  &\defeq
    \nabla\genfun(\pit_{\inidx+1})
    +\frac{\pit_{\inidx+1}-\pit_{\inidx}}{\proxj},
    \label{eq:prox_error}\\
  \norm{e_{\inidx}}
  &\leq
    \frac{\kappa_{\mathrm{in}}}{\proxj}
    \norm{\pit_{\inidx+1}-\pit_{\inidx}}.
    \label{eq:prox_accuracy}
\end{align}

\begin{enumerate}

\item \emph{Lower Bounds.} There exists $\genfun_{\mathrm{low}}$ and  $\underline{\prox}>0$ such that $\genfun(\dec)\geq\genfun_{\mathrm{low}}$ and $\proxj\geq\underline{\prox}>0$. 
Let 
\begin{equation}
  g_{\inidx}
  \defeq\norm{\nabla\genfun(\pit_{\inidx})},
  \qquad
  \Delta_0
  \defeq\genfun(\pit_0)-\genfun_{\mathrm{low}}.
\end{equation}

\item \emph{Stationarity.}
For any $\midtol>0$, unless $g_0\leq\midtol$ already, an iterate satisfying $g_{\inidx}\leq\midtol$ is reached within at most
\begin{equation}\label{eq:primal_bound}
  \innerbound
  \defeq
  \left\lceil
    \frac{2(1+\kappa_{\mathrm{in}})^2\Delta_0}
         {\underline{\prox}\,\midtol^2}
  \right\rceil
\end{equation}
proximal updates.
For an infinite sequence of such updates, the objective values decrease to a limit $\limval$ and $g_{\inidx}\to0$.

\item \emph{Accelerated convergence.}
Suppose the dynamics, running cost, all noncollision constraint functions (including endpoint constraints), and any additional objective terms are real-analytic.
Suppose the collision constraints are those of Sec.~\ref{sec:constraints}, using the robot kinematics of Sec.~\ref{sec:models} and fixed sphere, box, or finite point-cloud obstacles.

Assume that the proximal iterates eventually remain in a compact set $K\subset D$.
Assume also that the joint residual is bounded by a constant multiple of the gradient norm:
\begin{equation}\label{eq:joint_gradient_bound}
  \jresj\leq A g_{\inidx}
  \qquad\text{for some }A\geq1
\end{equation}
for all sufficiently large $\inidx$.

Then there exist an index $\inidx_0$, $\klexp\in(0,1)$, and $\klmod>0$ such that
\begin{equation}\label{eq:local_kl_residual}
  \lyap_{\inidx}^{\klexp}
  \leq\klmod\,g_{\inidx},
  \qquad
  \lyap_{\inidx}
  \defeq\genfun(\pit_{\inidx})-\limval\geq0,
\end{equation}
and~\eqref{eq:joint_gradient_bound} hold for every $\inidx\geq\inidx_0$.
If $\midtol\geq\schedfloor$ and $p\defeq\zetaone+1/(2\klexp)>1$, then
\begin{equation}\label{eq:primal_decay}
  g_{\inidx+1}
  \leq C_{\mathrm{acc}}g_{\inidx}^{p}
  \qquad
  \text{for }\inidx\geq\inidx_0
  \text{ with }g_{\inidx}>\midtol,
\end{equation}
where $C_{\mathrm{acc}}>0$ is given explicitly in the proof.

Set $\chi=C_{\mathrm{acc}}^{1/(p-1)}$.
The index $\inidx_0$ can be increased so that
$\chi g_{\inidx_0}<1$.
If $g_{\inidx_0}>\midtol$, the stopping test is
met within at most
\begin{equation}\label{eq:local_primal_bound}
  K_{\mathrm{loc}}
  \defeq
  \left\lceil
    \log_p\!\left(
      \frac{\log(1/(\chi\midtol))}
           {\log(1/(\chi g_{\inidx_0}))}
    \right)
  \right\rceil
\end{equation}
additional proximal updates after $\inidx_0$.
Otherwise, no additional updates are needed.
\end{enumerate}
\end{thm}
The proof is given in Appendix~\ref{app:proof_primal}.
The two bounds answer different questions. 
The bound $\innerbound$ in~\eqref{eq:primal_bound} counts the updates from any starting point and uses only descent and the inexactness condition~\eqref{eq:prox_accuracy}. 
The bound $K_{\mathrm{loc}}$ in~\eqref{eq:local_primal_bound} counts only the updates after the index $\inidx_0$ from which~\eqref{eq:local_kl_residual} and~\eqref{eq:joint_gradient_bound} hold. 
After $\inidx_0$, the count grows like $\log\log(1/\midtol)$ instead of $1/\midtol^{2}$. 
This mirrors finite-time stability in continuous time, where the fast phase begins once the trajectory is an a neighborhood of the equilibrium.
The stationarity part requires neither the KL inequality nor compactness. 
The accelerated convergence part bounds the updates after entry into the stated local regime and proves that our problem formulation satisfies a version of the KL inequality.
Condition~\eqref{eq:joint_gradient_bound} prevents constraint violations from keeping the joint residual large as the gradient shrinks.
Appendix~\ref{app:finite_time} gives sufficient local conditions for this bound near a feasible nondegenerate minimizer.

The connection to Lemma~\ref{lem:rescaled} follows by setting $\rescale=2\zetaone$.
The continuous decay exponent is then $\lyapexp=\klexp(2-\rescale)$, so
\begin{equation} \label{eq:ex_exp}
  p-1=\frac{1-\lyapexp}{2\klexp}.
\end{equation}
For $1\leq\rescale=2\zetaone<2$, \eqref{eq:ex_exp} shows that $\lyapexp<1$ in Lemma~\ref{lem:rescaled} is equivalent to $p>1$ in Theorem~\ref{thm:primal}. 
Under their respective hypotheses, the flow reaches a stationary point in finite time, while the proximal iteration reduces the gradient norm superlinearly until it reaches the requested tolerance.
The discrete step count nevertheless depends on the tolerance.

\begin{figure*}[t]
  \centering
  \includegraphics[width=\textwidth]{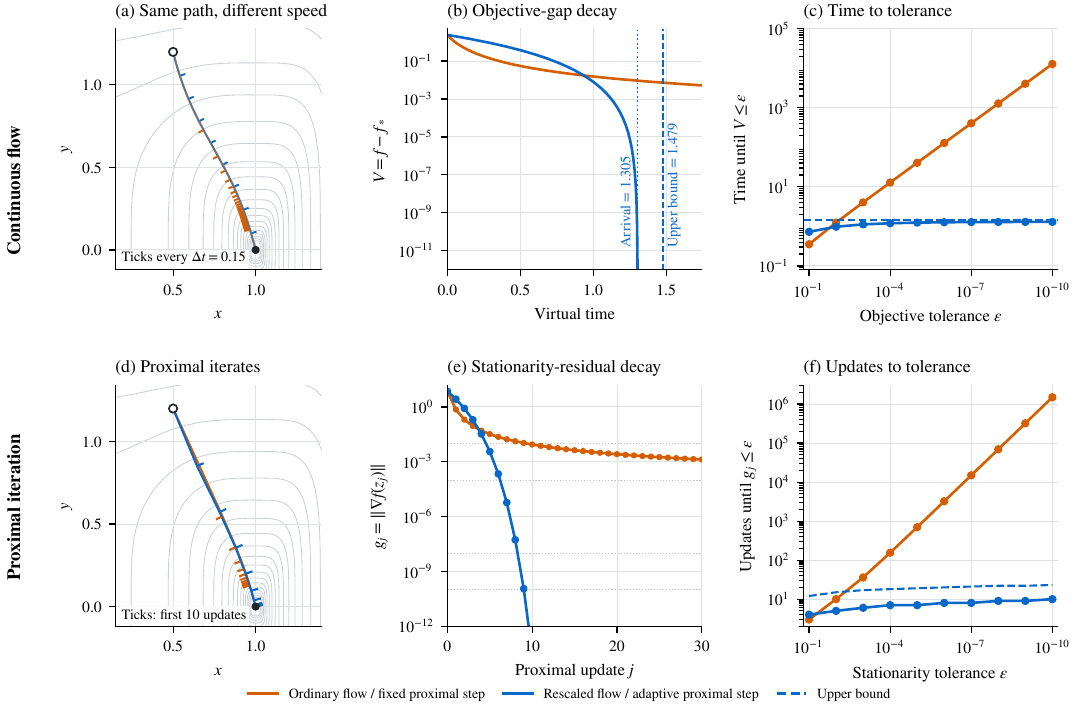}
  \caption{ Continuous and discrete acceleration for $f(x,y)=(x^2-1)^4+y^4$, starting from $(0.5,1.2)$. 
  The minima have KL exponent $3/4$. 
  Top: the ordinary gradient flow (orange) and the rescaled flow with $\beta=1$ (blue) follow the same path at different speeds; ticks mark equal virtual-time intervals.
  The rescaled flow reaches its limit in finite time.
  Bottom: proximal updates with fixed $\lambda=1$ (orange) and adaptive $\lambda_j=1/\|\nabla f(z_j)\|$ (blue), corresponding to the first schedule term with $\nu_1=3$, $\eta_\lambda c_1=1$, $r_j=\|\nabla f(z_j)\|$, and $\delta=0$.
  Each proximal subproblem is solved to numerical precision. 
  The same transverse tick marks are used in both path panels. 
  In the bottom-left panel, ticks mark the first ten updates of each method. 
  Columns show the paths or iterates, objective-gap or gradient-norm decay, and time or update counts to tolerance. 
  Dashed blue lines show upper bounds derived from a KL inequality 
  valid throughout the displayed trajectories. 
  In the top-middle panel, ``Arrival'' marks the actual settling time and ``Upper bound'' marks its conservative estimate.
  The continuous arrival-time bound is independent of tolerance; the discrete bound grows with the requested accuracy.
  The discrete rate has guaranteed exponent $p=7/6>1$.}
  \label{fig:flows}
\end{figure*}

The correspondence is summarized below, with
$g=\norm{\nabla\genfun}$ for the continuous flow.
\begin{center}
\small
\setlength{\tabcolsep}{3pt}
\renewcommand{\arraystretch}{1.15}
\begin{tabular}{@{}lll@{}}
\toprule
Role & Continuous flow & Proximal iteration \\
\midrule
Descent
& $\dot{\lyap}=-g^{2-\rescale}$
& Descent~\eqref{eq:prox_descent}
\\
KL inequality
& $\lyap^{\klexp}\leq\klmod g$
& $\lyap_{\inidx}^{\klexp}\leq\klmod g_{\inidx}$
\\
Resulting rate
& $\dot{\lyap}\leq-\lyapc\lyap^{\lyapexp}$
& $g_{\inidx+1}\leq C_{\mathrm{acc}}g_{\inidx}^{p}$
\\
Exponent condition
& $0<\lyapexp<1$
& $p>1$
\\
Conclusion
& Finite-time arrival
& Superlinear reduction
\\
Bound
& Time~\eqref{eq:rescaled_remaining_time}
& Updates~\eqref{eq:local_primal_bound}
\\
\bottomrule
\end{tabular}
\end{center}
\noindent Figure~\ref{fig:flows} illustrates this relationship on an objective with degenerate minima. 
Here $\jresj=g_{\inidx}$, so \eqref{eq:joint_gradient_bound} holds with $A=1$.
The rescaled flow arrives in finite time, while the adaptive proximal iteration reaches tighter stationarity tolerances in a slowly growing number of updates.

\subsection{Complete Algorithm and Guarantees}
\label{sec:outer}

We now combine the primal updates of Sec.~\ref{sec:primal} with multiplier and penalty updates.
The augmented Lagrangian retains the softplus terms of~\eqref{eq:al}, with fixed positive smoothing parameters.
Choose inner tolerances $\midtol>0$ with $\midtol\to0$, fixed family feasibility tolerances $\famtol\geq0$, and penalty-update parameters
$\pengrowth>1$ and $\peneta\in(0,1)$.
Algorithm~\ref{alg:flint} defines the sequence analyzed below; computational and penalty caps are deferred to Sec.~\ref{sec:extensions}.

\begin{algorithm}[t]
\caption{\methodname{}: convergence-analysis scheme}
\label{alg:flint}
\begin{algorithmic}[1]
  \REQUIRE $\dec_0$; $\mult_0=0$;
    $\pen_{\famidx,0}>0$; schedule constants

  \FOR{$\outidx=0,1,\ldots$}
    \STATE Fix the current smoothed objective
      $\genfun_{\outidx}(\dec)
        =\ALrho(\dec,\mult_{\outidx})$
    \STATE $\pit_0\leftarrow\dec_{\outidx}$;
      $\inidx\leftarrow0$
    \WHILE{$\norm{\nabla\genfun_{\outidx}
        (\pit_{\inidx})}>\midtol$}
      \STATE $\jresj\leftarrow
        r(\pit_{\inidx},\mult_{\outidx})$;
        choose $\proxj$ by~\eqref{eq:schedule}
      \STATE Compute $\pit_{\inidx+1}$ satisfying
        \eqref{eq:prox_descent}
        and~\eqref{eq:prox_accuracy}
      \STATE $\inidx\leftarrow\inidx+1$
    \ENDWHILE
    \STATE $\dec_{\outidx+1}\leftarrow\pit_{\inidx}$

    \FOR{each family $\famidx\in\famset$}
      \STATE Update $\mult_{\famidx,\outidx+1}$
        by~\eqref{eq:dual_eq}--\eqref{eq:dual_ineq}
        at $\dec_{\outidx+1}$ using
        $\pen_{\famidx,\outidx}$
      \STATE $\pen_{\famidx,\outidx+1}
        \leftarrow\pen_{\famidx,\outidx}$
      \IF{$\famfeas_{\famidx}(\dec_{\outidx+1})
          >\famtol$ and
          $\famfeas_{\famidx}(\dec_{\outidx+1})
          >(1-\peneta)
            \famfeas_{\famidx}(\dec_{\outidx})$}
        \STATE $\pen_{\famidx,\outidx+1}
          \leftarrow
          \pengrowth\,\pen_{\famidx,\outidx}$
      \ENDIF
    \ENDFOR
  \ENDFOR
\end{algorithmic}
\end{algorithm}

At each outer iteration, the middle loop refines the trajectory while holding the multipliers, penalties, and smoothing parameters fixed.
Each proximal subproblem is solved to the accuracy required by~\eqref{eq:prox_accuracy}.
Once the augmented-Lagrangian gradient meets $\midtol$, the solver updates the multipliers.
A family's penalty increases only when its violation exceeds its feasibility tolerance and has not decreased by the required factor.
Theorem~\ref{thm:primal} bounds the proximal updates needed by each middle loop.

The joint residual is used to choose the proximal step size, but it also provides a check on the current candidate.
A zero value means that the augmented-Lagrangian gradient is zero and all sampled constraints are satisfied.
The following proposition also explains when an inequality that is strictly satisfied must have a zero multiplier: 
\begin{prop}[Residual certificate]
\label{prop:certificate}
For fixed family parameters with
$\pen_{\famidx}>0$, the joint residual
$r(\dec,\mult)$ vanishes if and only if $\dec$
satisfies~\eqref{eq:disc_eq}--\eqref{eq:disc_ineq}
and
$\nabla_{\dec}\ALrho(\dec,\mult)=0$.
If $\mult$ is also a fixed point of
\eqref{eq:dual_eq}--\eqref{eq:dual_ineq}, then
$\mult_r\geq0$ and
$\mult_r\row_r(\dec)=0$ for every $r\in\ineqrows$.
\end{prop}

\begin{proof}
The joint residual is a sum of nonnegative terms, so it vanishes exactly when the gradient and every sampled constraint violation vanish.
For inequalities, a dual fixed point satisfies $\mult_r=\proj{\mult_r+\pen_{\famidx}\row_r(\dec)}$.
Thus $\mult_r\geq0$; if $\mult_r>0$, then $\row_r(\dec)=0$, establishing complementarity.
\end{proof}

We next consider what the algorithm achieves as these updates are repeated.
Theorem~\ref{thm:primal} ensures that each primal solve reaches its requested gradient tolerance.
The following result shows how the outer updates control constraint violations, provided the multipliers remain bounded.
It distinguishes between satisfying constraints to a chosen tolerance and making their violations tend to zero.
\begin{thm}[Stationarity and constraint satisfaction]
\label{thm:outer}
Suppose the hypotheses of the stationarity part of
Theorem~\ref{thm:primal} hold at each outer iteration
of Algorithm~\ref{alg:flint}.
Then every middle loop reaches its tolerance in
finitely many proximal updates, and
\begin{equation}\label{eq:outer_stationarity}
  \norm{\nabla\genfun_{\outidx}
    (\dec_{\outidx+1})}
  \leq\midtol\to0.
\end{equation}
If the multiplier sequence is bounded, then
\begin{equation}\label{eq:outer_tolerance}
  \limsup_{\outidx\to\infty}
    \proj{\famfeas_{\famidx}(\dec_{\outidx+1})}
  \leq\famtol
  \qquad(\famidx\in\famset).
\end{equation}
If, in addition, every $\epsilon_f=0$, then sampled violations and
inequality complementarity residuals vanish:
\begin{align}
  \famviol_{\famidx}(\dec_{\outidx+1})
    &\to0
    &&(\famidx\in\famset),
    \label{eq:outer_feasibility}\\
  \mult_{r,\outidx+1}\row_r(\dec_{\outidx+1})
    &\to0
    &&(r\in\ineqrows).
    \label{eq:outer_complementarity}
\end{align}
\end{thm}

\begin{proof}
Theorem~\ref{thm:primal} gives finite termination of each middle loop and~\eqref{eq:outer_stationarity}.

Fix a family $\famidx$ and write $a_{\outidx}
=\proj{\famfeas_{\famidx}(\dec_{\outidx})}$.
If its penalty sequence is bounded, multiplicative increases eventually stop.
The update rule then gives $a_{\outidx+1} \leq\max\{\famtol,(1-\peneta)a_{\outidx}\},$ which proves~\eqref{eq:outer_tolerance} for this family.

For a constraint $r$ in family $\famidx$, define $ w_{r,\outidx} \defeq \frac{\mult_{r,\outidx+1}-\mult_{r,\outidx}} {\pen_{\famidx,\outidx}}.$
The dual updates give $w_{r,\outidx}=\row_r(\dec_{\outidx+1})$ for equalities and
\begin{equation}\label{eq:dual_residual_identity}
  \proj{\row_r(\dec_{\outidx+1})}
    \leq\abs{w_{r,\outidx}},
  \qquad
  \mult_{r,\outidx+1}\row_r(\dec_{\outidx+1})
    =\mult_{r,\outidx+1}w_{r,\outidx}
\end{equation}
for inequalities.
If $\pen_{\famidx,\outidx}\to\infty$, bounded multipliers imply $w_{r,\outidx}\to0$.
Thus violations and complementarity vanish for such families, also proving~\eqref{eq:outer_tolerance}.

It remains to consider bounded-penalty families when $\famtol=0$.
The geometric decay above gives $\sum_{\outidx}a_{\outidx}<\infty$.
Once the penalty is constant, equality multiplier increments are absolutely summable, and the positive increments of each inequality multiplier are summable.
Because inequality multipliers are nonnegative, their total decrease cannot exceed their initial value plus their total increase.
Hence these multipliers also converge, giving $w_{r,\outidx}\to0$.
Equation~\eqref{eq:dual_residual_identity} and bounded multipliers now establish \eqref{eq:outer_feasibility}--\eqref{eq:outer_complementarity}.
\end{proof}

With bounded multipliers, each family's maximum sampled
violation eventually falls below $\famtol+\xi$ for every
$\xi>0$. 
If the family tolerances are zero, the sampled
violations tend to zero.
The complementarity conclusion then means that an inequality that is strictly satisfied at a limit point has a zero multiplier there.
If the family tolerances are zero and the penalties remain bounded, the proof shows that the multipliers converge as well.
The augmented-Lagrangian parameters therefore settle to fixed values.
Any accumulation point of the trajectories within the regularity domain is stationary for this limiting smoothed objective and satisfies the sampled constraints.
This does not require the trajectory sequence to converge to a single point.
Constraint qualifications can be used to establish multiplier boundedness in convergence analyses ~\cite{gauvin1977}.
Here, we assume directly that the generated multiplier
sequence remains bounded, so no separate constraint
qualification is needed.

Finally,  the realization result of Sec.~\ref{sec:heatflow} bounds the difference between a computed curve by Algorithm \ref{alg:flint} and the motion produced by its extracted controls.
\begin{cor}[A posteriori realization certificate]
\label{cor:realization_certificate}
For any computed decision vector $\dec$, let
$\state(t)=\interp{t}{\dec}$ be its Hermite interpolant
and define
\begin{align*}
  \mismen
    &\defeq\int_0^{\thoriz}
      \norm{\etac(\state(t),\dot{\state}(t))}^2\,dt,\\
  \ctrlen
    &\defeq\int_0^{\thoriz}
      \norm{\etau(\state(t),\dot{\state}(t))}^2\,dt.
\end{align*}
The trajectory generated by the extracted control,
initialized at $\state(0)$, satisfies
\eqref{eq:realization_bound} with these energies.
If Assumption~\ref{assum:coercive} also holds and
$\action[\state]\leq\actbound$, the energies may be
bounded using
\eqref{eq:sublevel_etac}--\eqref{eq:sublevel_u}.
\end{cor}

\begin{proof}
The Hermite interpolant is continuously differentiable.
Continuity of the extraction maps on the compact image of $(\state,\dot{\state})$ makes both energies finite.
Lemma~\ref{lem:realization} therefore applies; the action-dependent bounds follow from Lemma~\ref{lem:sublevel}.
\end{proof}
\noindent The action $\action[\state]$ in this certificate is the continuous action~\eqref{eq:action} of the returned interpolant.
When using quadrature to certify an upper bound on the action or either energy, the bound must account for quadrature error.

\section{Implementation and Extensions}
\label{sec:extensions}

\methodname{} applies to control-affine systems, including
underactuated robots. 
This section describes how we specialize
the formulation of Secs.~\ref{sec:heatflow} and~\ref{sec:method}
to the robot models used in our experiments. 
This section first describes the models and their running costs, then explains how to impose path and endpoint constraints. 
The section concludes with the structure of the Newton system and the update and stopping rules used in practice. 
The solver is implemented in C++ using Pinocchio~\cite{carpentier2019}, with a Python interface for the experiments.

\subsection{Robot Models and Running Costs}
\label{sec:models}
\label{sec:lagrangians}

The construction in Sec.~\ref{sec:heatflow} applies to fully actuated and underactuated control-affine systems under Assumption~\ref{assum:regularity}. 
Let $\state(t)=(q(t),v(t))$, where $q(t)$ and $v(t)$ are the
generalized coordinates and velocities. 
For the fully actuated robots considered here, we use the generalized torques as control inputs, so $G(q)=I$. 
Along an admissible motion, $\dot q(t)=v(t)$ and $\ctrl(t)=\tau(q(t),v(t),\dot v(t))$, where
\begin{multline}\label{eq:inverse_dynamics}
  \tau(q(t),v(t),a(t)) \defeq M(q(t))a(t) \\
  + C(q(t),v(t))v(t)+g(q(t)),
\end{multline}
where the matrix
$M(q(t))$ is the mass matrix, $C(q(t),v(t))v(t)$ is the vector of Coriolis and centrifugal forces, and $g(q(t))$ is the vector of gravitational forces.
Because the input spans all acceleration directions, a candidate state velocity $w=(w_q,w_v)$ at $y=(q(t),v(t))$ gives
\begin{equation}\label{eq:rigid_body_extraction}
  \etac(y,w)=w_q-v(t),
  \hspace*{0.25cm}
  \etau(y,w)=\tau(q(t),v(t),w_v).
\end{equation}
Thus the dynamics mismatch along a candidate curve is $\dot q(t)-v(t)$, and its extracted control is $\tau(q(t),v(t),\dot v(t))$.

The full variant penalizes torque and may also penalize deviations from a reference posture:
\begin{equation}\label{eq:full_running_cost}
  \runcost(\state(t),\ctrl(t))
  = \ctrl(t)^\top W\ctrl(t)
    + \sum_{a\in\mathcal R}\frac{w_a}{2}\,
      h_a(\state(t))^2 .
\end{equation}
Here $W$ is diagonal and positive definite, with $W=I$ unless stated otherwise and $w_a>0$.
This cost satisfies Assumption~\ref{assum:coercive} with $\coa=\lambda_{\min}(W)$ and $\cob=0$.
The kinetic variant sets $\runcost\equiv0$, leaving only the kinematic mismatch in the AGHF Lagrangian:
\begin{equation}\label{eq:kinetic_lagrangian}
  \Lagr_{\mathrm{kin}}(\state(t),\dot{\state}(t))
  = \kaghf\norm{\dot q(t)-v(t)}^2 .
\end{equation}
We use this variant for feasibility problems. 
Prescribed torque limits remain sampled path constraints. 
Although the zero running cost is not coercive, Lemma~\ref{lem:realization} still bounds the realization error using the mismatch and control energies of the returned curve.

\subsection{Path and Endpoint Constraints}
\label{sec:constraints}

Table~\ref{tab:declared_constraints} lists the constraints used in Sec.~\ref{sec:experiments}. 
An interior constraint is evaluated along the trajectory using~\eqref{eq:row}.
A boundary constraint acts on one endpoint, and a coupled constraint acts on both.
Interior constraints are evaluated at the nodes and, where specified, at $n_{\mathrm{sub}}$ additional times per segment.
These samples use the Hermite interpolant and introduce no new decision variables. 
At each sample, torque limits are evaluated using the control extracted from the interpolant.

\begin{table}[t]
  \centering
  \caption{Constraint families used in the experiments.
  CoP denotes the center of pressure.}
  \label{tab:declared_constraints}
  \small
  \setlength{\tabcolsep}{3pt}
  \begin{tabular}{@{}llll@{}}
    \toprule
    Family & Declared function & Type & Placement \\
    \midrule
    Collision         & Obstacle residual           & $\leq 0$ & Interior \\
    Torque limits     & $\tau-\tau_{\max},\ \tau_{\min}-\tau$
                                                    & $\leq 0$ & Interior \\
    State limits      & Bounds on $q,v$             & $\leq 0$ & Interior \\
    Wrench cone       & Friction, CoP, torsion      & $\leq 0$ & Interior \\
    Task space        & Swing foot, torso, pelvis   & $\leq 0$ & Interior \\
    Foot orientation  & Kinematic residual          & $=0$    & Interior \\
    End-effector goal & Workspace residual          & $=0$    & Boundary \\
    Landing, impact   & $\Phi$                      & $=0$    & Boundary \\
    Periodicity       & $\Psi$                      & $=0$    & Coupled  \\
    \bottomrule
  \end{tabular}
\end{table}

\subsubsection{Collision Constraints}

At a sample time $t$, write $q=q(t)$ for the robot configuration.
We represent each link by a capsule or by a set of spheres.
For a capsule with axis endpoints $p_0(q)$ and $p_1(q)$, let $p_e(q,\alpha)=(1-\alpha)p_0(q)+\alpha p_1(q)$ for $\alpha\in I_e=[0,1]$.
For a sphere, take $I_e=\{0\}$ and let $p_e(q,0)$ be its center.
Write $r_e$ for the primitive radius.

For a solid obstacle $O_j$, let $d(p,O_j)=\min_{o\in O_j}\norm{p-o}$and write $h(q,\alpha)=d(p_e(q,\alpha),O_j)$. 
When the sphere center or capsule axis lies outside the obstacle, the clearance constraint is
\begin{equation}\label{eq:collision_clearance}
  \con_a(q)=r_e-\min_{\alpha\in I_e}h(q,\alpha)\leq 0.
\end{equation}
For a box obstacle, the squared distance is piecewise quadratic along the capsule axis, so the closest point can be found in closed form. 
Inside a solid obstacle, the solver uses a penetration residual.

\begin{prop}[Derivatives of the collision constraint]
\label{prop:collision_derivatives}
Suppose the minimum in~\eqref{eq:collision_clearance} is attained at a unique $\alpha^\star$, and let $p^\star=p_e(q,\alpha^\star)$.
Suppose $p^\star\notin O_j$ has a unique nearest obstacle point $o^\star$. 
Let $\hat n=(p^\star-o^\star)/\norm{p^\star-o^\star}$ and let $J$ be the Jacobian of $p_e$ with respect to $q$, holding $\alpha=\alpha^\star$ fixed. 
Then
\begin{equation}\label{eq:collision_gradient}
  \nabla_q\con_a(q)=-J^\top\hat n .
\end{equation}
For a capsule, $J=(1-\alpha^\star)J_0+\alpha^\star J_1$, where $J_0$ and $J_1$ are the endpoint Jacobians.
Where the point kinematics and distance are $C^2$, define the
constraint Hessian with $\alpha$ held fixed by
\begin{equation}\label{eq:collision_hessian}
  H_{\mathrm{fix}}
  =-J^\top\nabla_p^2 d(p^\star,O_j)J
   -\sum_{k=1}^{3}\hat n_k\,\nabla_q^2 p_{e,k}(q,\alpha^\star).
\end{equation}
For a sphere, or a capsule whose same endpoint remains closest in a neighborhood of $q$, $\nabla_q^2\con_a(q)=H_{\mathrm{fix}}$.
For an interior closest point with $h_{\alpha\alpha}>0$,
\begin{equation}\label{eq:capsule_hessian}
  \nabla_q^2\con_a(q)
  =H_{\mathrm{fix}}
   +\frac{(\nabla_q h_\alpha)(\nabla_q h_\alpha)^\top}
          {h_{\alpha\alpha}},
\end{equation}
with derivatives of $h$ evaluated at $(q,\alpha^\star)$.
\end{prop}

\begin{proof}
The gradient of the distance at $p^\star$ is $\hat n$.
For a fixed center or endpoint, the chain rule gives \eqref{eq:collision_gradient} and~\eqref{eq:collision_hessian}.
At an interior closest point, $h_\alpha(q,\alpha^\star)=0$, so motion along the link contributes nothing to the gradient.
Differentiating this condition gives $\nabla_q\alpha^\star=-\nabla_q h_\alpha/h_{\alpha\alpha}$.
Substitution into the derivative of $-\nabla_q h(q,\alpha^\star)$ gives~\eqref{eq:capsule_hessian}.
\end{proof}
If several points on the capsule axis attain the minimum, the clearance value is still well defined. 
The solver uses one minimizing point to form its local Newton model.
At such a tie, the constraint can lack a classical gradient or Hessian.
In particular, the interior correction in \eqref{eq:capsule_hessian} requires $h_{\alpha\alpha}>0$.

At configuration $q$, let $\mathcal N$ index the $K$ cloud points
nearest to the sphere center or the midpoint of the capsule axis.
For each $i\in\mathcal N$, let $c_i(q)$ be the collision residual
between point $i$ and the sphere or capsule.
At each sample, we combine these residuals into one constraint per sphere or capsule,
\begin{equation}\label{eq:cloud_constraint}
  c_{\mathrm{pc}}(q)
  = \frac{1}{\gamma}\log\sum_{i\in\mathcal N}e^{\gamma c_i(q)}
  \leq 0, \qquad \gamma>0.
\end{equation}
Let $w_i=e^{\gamma c_i(q)}/\sum_{j\in\mathcal N}e^{\gamma c_j(q)}$.
While $\mathcal N$ is fixed and the individual residuals are twice differentiable, the gradient is their weighted average, $\bar g=\nabla_q c_{\mathrm{pc}}=\sum_{i\in\mathcal N}w_i g_i$, where $g_i=\nabla_q c_i$. 
Differentiating the weights gives the additional curvature term in
\begin{equation}\label{eq:cloud_hessian}
  \nabla_q^2 c_{\mathrm{pc}}
  = \sum_{i\in\mathcal N} w_i
    \bigl[\nabla_q^2 c_i
    + \gamma(g_i-\bar g)(g_i-\bar g)^\top\bigr].
\end{equation}
For spheres, we use the full Hessian in~\eqref{eq:cloud_hessian}.
For capsules, all selected points contribute to the gradient and its covariance term. 
We approximate the sum of individual Hessians by omitting terms with small softmax weights or points at numerically zero distance from the capsule axis segment.

Ties within $\mathcal N$ give equal weights to equal residuals.
If two points tie for the last place in $\mathcal N$, the solver uses the set returned by the neighbor search. 
At such a switch, the selected branch gives the derivatives used in the Newton step.

\subsubsection{Free and Coupled Endpoints}

The experiments use two extensions of the prescribed endpoint conditions~\eqref{eq:bc}. 
A terminal constraint releases components of the final state and imposes
\begin{equation}\label{eq:terminal_manifold}
  \Phi(\state(\thoriz))=0.
\end{equation}
A coupled constraint releases components of both endpoint states and imposes
\begin{equation}\label{eq:coupled_endpoints}
  \Psi(\state(0),\state(\thoriz))=0.
\end{equation}
The released components enter the decision vector, and the components of $\Phi$ or $\Psi$ enter~\eqref{eq:disc_problem} as equality constraints.

For reaching tasks, the terminal configuration is free and the end effector must reach a workspace goal.
We use the terminal position error either as an equality constraint or as a squared residual in the objective. 
For walking, the terminal configuration places the swing foot on the ground with a prescribed orientation.
An inelastic impact map gives the post-impact velocity from the pre-impact velocity~\cite{zhang2024raptor}. For a periodic gait, the initial state equals the post-impact terminal state with the legs exchanged.

The discrete results of Sec.~\ref{sec:method} apply to the enlarged decision vector under their stated hypotheses. 
The accelerated rate in Theorem~\ref{thm:primal} requires the endpoint maps and any added terminal costs to be real-analytic.
The realization bound of Lemma~\ref{lem:realization} applies with the rollout initialized at $\state(0)$. 
For the continuous heat flow, the endpoint conditions must also make the boundary term in~\eqref{eq:descent_variation} vanish for the action descent proof to carry over~\cite{liu2020freeterminal}.

\subsection{Solver Implementation}

\label{sec:impl_linalg}

Each Hermite--Simpson segment couples at most four neighboring node states. 
This limits the bandwidth of the Newton system~\eqref{eq:newton_system} and makes the cost of its factorization linear in the number of segments.

\begin{prop}[Banded Hessian]\label{prop:banded_hessian}
With fixed endpoints, the Hessian of~\eqref{eq:al} has block half-bandwidth at most three on each twice-differentiable branch.
If the proximal Newton matrix is positive definite, its block Cholesky factorization costs $O(\Nseg\,\nx^3)$ operations.
\end{prop}

\begin{proof}
Write $T_r(\row_r)$ for the contribution of sampled constraint $r$ to~\eqref{eq:al}. 
The chain rule gives
\begin{equation}\label{eq:al_hessian}
  \nabla_{\dec}^{2}\ALrho
  = \nabla^{2}\action
  + \sum_{r\in\eqrows\cup\ineqrows}
    \bigl(T_r'\nabla^{2}\row_r
    + T_r''\nabla\row_r\,\nabla\row_r^\top\bigr),
\end{equation}
where $T_r'$ and $T_r''$ are evaluated at $\row_r(\dec)$.
Each segment of~\eqref{eq:hs_action} and each sampled path constraint depend on at most four consecutive nodes. 
Their Hessian blocks therefore vanish when the node indices differ by more than three. 
The proximal term adds only a diagonal shift. With this fixed bandwidth, each of the $\Nseg-1$ interior blocks costs $O(\nx^3)$ to factor.
\end{proof}

For free or coupled endpoints, we order the released endpoint variables last.
The interior matrix keeps its banded structure, and eliminating the interior variables leaves a small dense Schur-complement system for the endpoints. 
If the factorization encounters a nonpositive pivot, the solver uses truncated conjugate gradients~\cite{steihaug1983}. 
A Mor\'e--Sorensen trust-region method is also available for bordered systems.
We evaluate rigid-body derivatives with Pinocchio~\cite{carpentier2019} or with robot-specific C code generated by CasADi~\cite{andersson2019casadi}.

\section{Experiments}
\label{sec:experiments}

We evaluate the solve time and success rate of \methodname{} on reaching, mobile manipulation, and periodic walking tasks.
We first compare \methodname{} with trajectory optimizers on the Kinova arm and Digit humanoid.
We then study obstacle avoidance with box and point-cloud representations, reaching in furnished
apartments with TidyBot, and walking on flat ground and stairs with Talos. 
Finally, we examine how the discretization and adaptive step size affect solver performance.

\subsection{Experimental Protocol}

For solvers we run ourselves, we use the same initial guess and success criterion within each benchmark. 
We evaluate each returned trajectory by forward simulation under a tracking controller and compare control effort when the solvers optimize the same objective.
Baseline settings follow the published procedure or are selected from a preregistered grid. 
Solve-time statistics include every run that returns a trajectory. 
A run that stops before its convergence test holds is scored on its returned trajectory like any other. 
Runs stopped by a wall-clock limit return no trajectory and are marked in the tables.

We time our runs on an AMD Ryzen 9 5950X with one NVIDIA RTX A6000 GPU, with \methodname{} limited to four CPU threads. 
Every baseline also ran on this machine. For the SPARROWS comparison, we ran the six planners again with their authors' code.
Reported solve times exclude the one-time model construction. 
The Kinova experiments use the code-generated backend, and the other robots use the runtime backend. 
The benchmark identifiers in parentheses link each experiment to its setup in Appendix~\ref{app:experimental_setup}.
Appendix~\ref{app:comparison_protocols} describes the comparison protocol and how each compared method was tuned to identify their best possible performance. 
Within each benchmark, boldface marks the best value for each metric and underlining marks the second-best distinct value.
Tied values receive the same formatting.

\subsection{Reaching on the Kinova Arm and Digit Humanoid}

\subsubsection{Kinova Gen3 Arm}
We use constrained reaching on the Kinova Gen3 to compare \methodname{} with BLAZE and MAGMA, two earlier heat-flow methods evaluated on this arm, and with two direct solvers, acados and Aligator. 
The arm must reach a prescribed terminal state in ten sphere scenes from~\cite{phlame2025} and eight box scenes from~\cite{michaux2024sparrows}. 
The kinetic variant (benchmark K1) tests how quickly \methodname{} can reach the goal while avoiding obstacles and respecting joint and torque limits. 
The full variant (benchmark K2) also minimizes control effort.

Both variants pass all 18 scenes (Table~\ref{tab:reaching_results}).
With the same control-effort objective as BLAZE, the full variant is over 100 times faster on both scene sets, with mean tracked effort within 8\% of BLAZE's. 
The largest speedup occurs on the box scenes, where the kinetic variant solves all eight problems about 800 times faster than MAGMA.

\begin{table*}[t]
  \centering
  \caption{Reaching results by robot and scene set. 
  Solved gives the number of successful trials out of the number attempted.
  Time is the median solve time in seconds, with the 25th--75th percentiles in parentheses; for Digit, the parentheses give the range over the three tasks. 
  Effort is mean tracked control effort $\int_0^{\thoriz}\norm{\ctrl(t)}^2\,dt$.
  Kinova effort is averaged over passing scenes. 
  Digit effort includes unsuccessful rollouts and is reported in thousands.
  Arrows indicate the preferred direction. 
  Within each scene set, boldface marks the best value and underlining the second-best distinct value. 
  Ties receive the same formatting.}
  \label{tab:reaching_results}
  \footnotesize
  \setlength{\tabcolsep}{1.5pt}
  \begin{tabular}{@{}lrrr@{\hspace{6pt}}rrr@{\hspace{10pt}}lrrr@{}}
    \toprule
    \multicolumn{7}{c}{Kinova Gen3} &
    \multicolumn{4}{c}{Digit humanoid} \\
    \cmidrule(lr){1-7} \cmidrule(lr){8-11}
    & \multicolumn{3}{c}{Sphere scenes}
    & \multicolumn{3}{c}{Box scenes}
    & & \multicolumn{3}{c}{Reaching tasks} \\
    \cmidrule(lr){2-4} \cmidrule(lr){5-7} \cmidrule(lr){9-11}
    Solver
      & Solved\,$\uparrow$ & Time (s)\,$\downarrow$ & Effort\,$\downarrow$
      & Solved\,$\uparrow$ & Time (s)\,$\downarrow$ & Effort\,$\downarrow$
      & Solver
      & Solved\,$\uparrow$ & Time (s)\,$\downarrow$ & Effort ($10^3$)\,$\downarrow$ \\
    \midrule
    \methodname{} kinetic (K1)
      & \textbf{10/10} & \textbf{0.024}\iqr{0.022}{0.026} & 868
      & \textbf{8/8}   & \textbf{0.014}\iqr{0.007}{0.021} & 640
      & \methodname{} full (D1) & \textbf{3/3} & \textbf{0.015}\iqr{0.012}{0.018} & 49 \\
    \methodname{} full (K2)
      & \textbf{10/10} & \underline{0.041}\iqr{0.031}{0.048} & 630
      & \textbf{8/8}   & \underline{0.032}\iqr{0.020}{0.037} & \underline{522}
      & acados~\cite{verschueren2022acados}
      & \textbf{3/3} & 1041\iqr{650}{1230} & \textbf{6} \\
    acados~\cite{verschueren2022acados}
      & \textbf{10/10} & 3.15\iqr{2.40}{4.11} & \textbf{382}
      & \textbf{8/8}   & 1.43\iqr{1.28}{2.32} & \textbf{362}
      & Aligator~\cite{jallet2025proxddp}
      & 0/3 & 75.6\iqr{7.4}{79.3} & 147 \\
    Aligator~\cite{jallet2025proxddp}
      & \textbf{10/10}  & 25.0\iqr{14.9}{37.6} & 636
      & \underline{5/8} & 92.4$^\dagger$\iqr{40.5}{98.9} & 590
      & Crocoddyl~\cite{mastalli2022feasibility}
      & \underline{2/3} & 20.8\iqr{20.3}{21.4} & \underline{8} \\
    BLAZE~\cite{blaze2025}
      & \underline{9/10} & 4.08\iqr{3.53}{4.72} & \underline{584}
      & \textbf{8/8}     & 4.25\iqr{3.31}{4.52} & 549
      & PHLAME~\cite{phlame2025}
      & \textbf{3/3} & \underline{0.408}\iqr{0.347}{0.593} & 56 \\
    MAGMA~\cite{magma2026}
      & 8/10 & 9.57\iqr{7.71}{13.2} & 736
      & \textbf{8/8} & 10.9\iqr{10.5}{13.2} & 605
      & RAPTOR~\cite{zhang2024raptor}
      & \textbf{3/3} & 0.759\iqr{0.393}{2.39} & 62 \\
    \bottomrule
  \end{tabular}
  \par\smallskip
  \begin{minipage}{0.97\textwidth}
    \footnotesize
    $^\dagger$Median over the five box scenes Aligator completed.
    The other three reached the 1800~s time limit.
    Digit timings for acados exclude one-time code generation.
  \end{minipage}
\end{table*}

\subsubsection{Digit Humanoid}
We follow the Digit setup of~\cite{phlame2025}, in which the left foot is fixed to the world, and evaluate three reaching tasks on the 22-joint humanoid.
We use the published configurations for PHLAME, Crocoddyl, and Aligator and extend the comparison to acados and RAPTOR. 
We report the full variant of \methodname{} (benchmark D1) because it penalizes squared torque, allowing us to compare the effort required to execute each motion as well as the time required to plan it.
A successful rollout must reach the terminal state with a maximum absolute error below $0.05$.

\begin{figure*}[t]
  \centering
  \includegraphics[width=\textwidth]{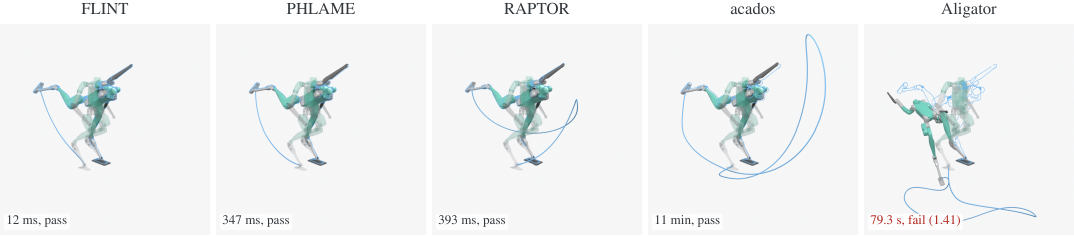}
  \caption{Digit stretch task (benchmark D1) for five solvers.
  Each panel shows the tracked rollout: the start pose is light, the end pose is solid, the goal is the blue outline, and the blue line traces the right foot.
  Digit's left foot is fixed to the world (dark plate), and the benchmark includes no ground constraint.
  Each label gives the solve time and the result of the success test, with the final-state error of a failed run in parentheses.
  Table~\ref{tab:reaching_results} reports all three tasks.}
  \label{fig:digit_stretch}
\end{figure*}

\methodname{} reaches all three goals with a median solve time of 15~ms (Table~\ref{tab:reaching_results}). 
Among the other solvers that reach all three, PHLAME is the fastest and takes about 27 times as long. 
The comparison with acados shows the tradeoff between planning time and control effort: acados uses about one-eighth of the tracked effort of \methodname{}, but takes a median of 17~minutes per solve.
Figure~\ref{fig:digit_stretch} shows the tracked rollouts on the stretch task.

\subsection{Planning in Cluttered Scenes}

\subsubsection{Kinova arm on the SPARROWS benchmark}
The SPARROWS benchmark~\cite{michaux2024sparrows} contains 100 scenes at each of three obstacle counts: 10, 20, and 40 boxes. 
We use these scenes to test how clutter, obstacle representation, and the choice of terminal goal affect the success of \methodname{}.

With the box geometry and a prescribed terminal joint configuration (benchmark S1), we compare against the six planners that \cite{michaux2024splanning} evaluated on the same scenes.
We ran all six again on the machine that times \methodname{}, with the authors' public code and the settings reported in~\cite{michaux2024sparrows}, and one test scored every planner: the success test of the simulator of~\cite{michaux2024sparrows}.
Appendix~\ref{app:sparrows_baselines} lists the code, the settings, and what each time measures.
Like \methodname{}, CHOMP, TrajOpt, MPOT, and cuRobo plan a complete trajectory.
SPARROWS and ARMTD replan during execution, and their time is that of one planning step.

The six baselines are kinematic planners.
In particular, they plan the joint motion and leave the torques to a tracking controller, and the test scores the motion that they plan.
\methodname{} solves a harder problem. 
It plans the motion together with the joint torques through the arm's dynamics, and the test scores the PD-tracked rollout of those torques.
Even so, its median complete solve takes less time than one planning step of SPARROWS or ARMTD, and it is 7 to 39 times faster than the fastest complete-trajectory baseline at each obstacle count (Table~\ref{tab:sparrows_box}).
At 40 obstacles, \methodname{} reaches the most goals, 49 against 43 for SPARROWS.
At 10 obstacles, cuRobo reaches 4 more goals than \methodname{}, and at 20 obstacles SPARROWS reaches 2 more, but \methodname{} is always at least second best despite solving a trajectory optimization that considers the robot dynamics. 

\begin{table}[t]
  \centering
  \caption{Kinova results on the SPARROWS box scenes (benchmark S1), with 100 scenes at each obstacle count.
    All seven planners ran on the same computer, and one test scored them all (Appendix~\ref{app:sparrows_baselines}).
    Model: \methodname{} plans dynamically, that is, the motion together with the joint torques through the arm's dynamics, and the test scores its PD-tracked rollout.
    The six baselines plan kinematically, that is, the joint motion only, and the test scores the planned motion.
    The columns give the number of obstacles.
    Times are medians over the runs that return a trajectory; Table~\ref{tab:sparrows_times} gives the 25th--75th percentiles.
    The two starred planners replan during execution, and their time is that of one 0.5~s planning step.
    Bold and underline mark the best and second-best goal counts, and the best and second-best times for a complete trajectory.}
  \label{tab:sparrows_box}
  \small
  \setlength{\tabcolsep}{2.5pt}
  \begin{tabular}{@{}llrrr@{\hspace{8pt}}rrr@{}}
    \toprule
      & & \multicolumn{3}{c}{Goals reached $\uparrow$}
      & \multicolumn{3}{c}{Time (ms) $\downarrow$} \\
    \cmidrule(lr){3-5}\cmidrule(l){6-8}
    Planner & Model & 10 & 20 & 40 & 10 & 20 & 40 \\
    \midrule
    \methodname{} & Dynamic
      & \underline{86} & \underline{66} & \textbf{49}
      & \textbf{2.8} & \textbf{11} & \textbf{35} \\
    \addlinespace
    SPARROWS\textsuperscript{*} & Kinematic
      & \underline{86} & \textbf{68} & \underline{43}
      & 96 & 118 & 147 \\
    ARMTD\textsuperscript{*} & Kinematic
      & 81 & 49 & 18
      & 134 & 224 & 374 \\
    CHOMP & Kinematic
      & 60 & 25 & 11
      & \underline{111} & 489 & 664 \\
    TrajOpt & Kinematic
      & 76 & 58 & 34
      & 602 & 3{,}590 & 8{,}060 \\
    MPOT & Kinematic
      & 49 & 21 & 10
      & 11{,}000 & 19{,}400 & 35{,}500 \\
    cuRobo & Kinematic
      & \textbf{90} & 62 & 39
      & 219 & \underline{233} & \underline{255} \\
    \bottomrule
  \end{tabular}
\end{table}

\begin{figure*}[t]
  \centering
  \includegraphics[width=\textwidth]{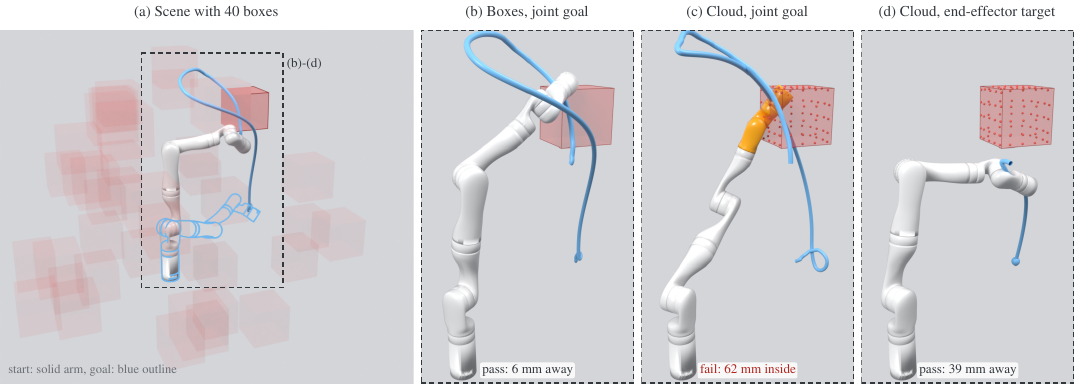}
  \caption{\methodname{} on one 40-obstacle SPARROWS scene with three inputs (benchmarks S1, S4, and S6): the first scene, in index order, in which the three cases pass, fail, and pass.
  (a) The scene: all 40 true boxes (faint), the start pose (solid arm), the goal configuration of (b) and (c) (blue outline), and the region enlarged in (b)--(d).
  (b)--(d) Tracked rollouts at their closest approach to the outlined box; the blue line traces the end effector, the other boxes are hidden, and orange marks links inside the box.
  In (b) and (c), the arm must end in the prescribed joint configuration.
  With a sensed point cloud (c), the arm passes between the sampled points and enters a true box by 62~mm.
  In (d), only the end effector must reach the target position, so the arm chooses its own final configuration and the motion avoids the box.}
  \label{fig:sparrows_scene}
\end{figure*}

We next give \methodname{} either the box geometry or a sensed point cloud of the same scene (benchmarks S1--S6). 
For both inputs, we check the tracked trajectory against the ground-truth obstacle meshes. 
With a prescribed terminal joint configuration, switching from boxes to point clouds reduces success on the densest scenes from 49 to 28 out of 100.
Giving the arm only an end-effector target leaves it free to choose its final joint configuration.
With that target imposed as an equality, it reaches 77 goals with boxes and 68 with the point cloud.
A soft goal gives shorter median solve times at every obstacle count (Table~\ref{tab:sparrows_inputs}).
Figure~\ref{fig:sparrows_scene} shows a scene in which the point cloud fails with a joint goal but passes with an end-effector target.

\begin{table}[t]
  \centering
  \caption{\methodname{} on the same SPARROWS scenes with box or point-cloud input. 
  Each tier contains 100 scenes. 
  For the end-effector task, both goal formulations use the same 10~mm success tolerance. 
  Bold and underline mark the best and second-best distinct values within each terminal task and obstacle count. 
  Times are medians per complete solve, with the 25th--75th percentiles below.}
  \label{tab:sparrows_inputs}
  \small
  \setlength{\tabcolsep}{3pt}
  \begin{tabular}{@{}lrrr@{\quad}rrr@{}}
    \toprule
      & \multicolumn{3}{c}{Goals reached $\uparrow$}
      & \multicolumn{3}{c}{Median time (ms) $\downarrow$} \\
    \cmidrule(lr){2-4}\cmidrule(l){5-7}
    Obstacles & 10 & 20 & 40 & 10 & 20 & 40 \\
    \midrule
    \multicolumn{7}{@{}l}{\emph{Prescribed terminal joint configuration}} \\
    Boxes (S1)
      & \textbf{86} & \textbf{66} & \textbf{49}
      & \textbf{2.8} & \textbf{11} & \textbf{35} \\
      & & & & \scriptsize(0.2--9.1) & \scriptsize(3.8--27) & \scriptsize(12--43) \\
    Cloud (S4)
      & \underline{74} & \underline{44} & \underline{28}
      & \underline{4.5} & \underline{17} & \underline{51} \\
      & & & & \scriptsize(1.3--17) & \scriptsize(5.8--43) & \scriptsize(19--65) \\
    \addlinespace
    \multicolumn{7}{@{}l}{\emph{End-effector position target}} \\
    Boxes, soft (S2)
      & \textbf{94} & \underline{80} & \textbf{78}
      & \textbf{4.8} & \textbf{9.2} & \textbf{18} \\
      & & & & \scriptsize(3.5--7.4) & \scriptsize(5.2--25) & \scriptsize(10--42) \\
    Boxes, equality (S3)
      & \underline{93} & \textbf{85} & \underline{77}
      & 11 & 32 & 46 \\
      & & & & \scriptsize(7.9--25) & \scriptsize(15--42) & \scriptsize(36--58) \\
    Cloud, soft (S5)
      & 89 & 77 & 63
      & \underline{7.9} & \underline{14} & \underline{26} \\
      & & & & \scriptsize(5.0--15) & \scriptsize(6.4--25) & \scriptsize(12--63) \\
    Cloud, equality (S6)
      & 91 & 77 & 68
      & 17 & 48 & 76 \\
      & & & & \scriptsize(12--45) & \scriptsize(16--84) & \scriptsize(48--107) \\
    \bottomrule
  \end{tabular}
\end{table}

\subsubsection{TidyBot in furnished apartments}
TidyBot must coordinate its mobile base and arm to reach an end-effector target in a furnished ReplicaCAD room~\cite{szot2021habitat}. 
Of the 63 rooms, 58 admit a collision-free starting placement and form the benchmark.
Each room is represented by a point cloud of 120{,}000 to 130{,}000 points.

The kinetic variant (benchmark T1) reaches the target without collision in 49 rooms, with a median planning time of 20~ms (Table~\ref{tab:tidybot_results}). 
Adding a torque cost (benchmark T2) raises the median to 294~ms. 
The full variant avoids collision in 49 rooms, but two of those trajectories finish outside the goal tolerance.

\begin{table}[t]
  \centering
  \caption{TidyBot reaching in 58 furnished rooms. Success requires a collision-free tracked trajectory ending within 10~mm of the target. Goal error and solve time are medians; the parentheses give the 25th--75th percentiles of the solve time. 
  Bold and underline mark the best and second-best values.}
  \label{tab:tidybot_results}
  \small
  \setlength{\tabcolsep}{4pt}
  \begin{tabular}{@{}lrrr@{}}
    \toprule
    Variant & Goals reached $\uparrow$ & Error (mm) $\downarrow$
      & Time (ms) $\downarrow$ \\
    \midrule
    Kinetic (T1) & \textbf{49} & \textbf{0.07} & \textbf{20}\iqr{16}{113} \\
    Full (T2)    & \underline{47} & \underline{1.13}
                 & \underline{294}\iqr{221}{376} \\
    \bottomrule
  \end{tabular}
\end{table}

\subsection{Periodic Walking Gaits on Talos}

We evaluate six level-ground gaits, ranging from marching in place to a 0.30~m stride (benchmark G1), and a step-over-step stair gait (benchmark G2). 
The solver chooses both endpoints of each step.
After foot impact and exchange of the stance and swing legs, the terminal state must match the initial state. 
We compare only with RAPTOR~\cite{zhang2024raptor} because it is the only baseline that is natively capable of optimizing both endpoints under this periodicity constraint. 
We evaluate both solvers on all seven gaits.

\begin{figure*}[t]
  \centering
  \includegraphics[width=\textwidth]{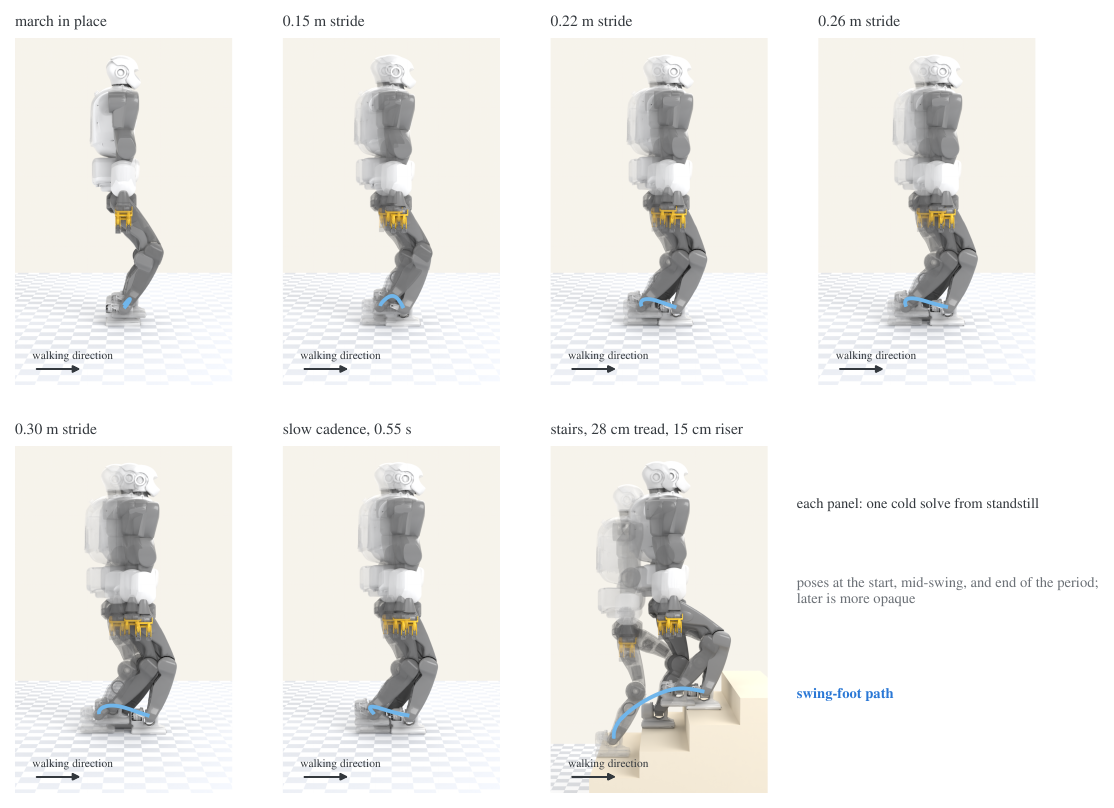}
  \caption{Talos gaits on level ground (benchmark G1) and on stairs with 28~cm treads and 15~cm risers (benchmark G2). 
  Each panel shows the start, mid-swing, and end of one optimized step.
  The blue curve traces the swing foot.}
  \label{fig:talos_gallery}
\end{figure*}

Starting from a static standing pose as its initial guess, \methodname{} produces all seven gaits shown in Fig.~\ref{fig:talos_gallery}. 
On level ground, RAPTOR reaches its default iteration limit on all six tasks. 
With extended limits, it finds five periodic gaits. 
The difference appears during rollout: on each of those five gaits, the center of pressure crosses the edge of the stance foot, with a maximum excursion of 3.9~mm. 
The six \methodname{} gaits keep the center of pressure at least 25~mm inside the foot and pass every rollout check (Table~\ref{tab:talos_gaits}).

On stairs, \methodname{} computes a passing gait in 263~ms. 
The swing foot clears the stair geometry by at least 8~mm at the interior trajectory nodes. 
RAPTOR did not produce a passing stair gait.

\begin{table*}[t]
  \centering
  \caption{Talos walking gaits. 
  A gait passes if it closes through impact and satisfies the contact, torque, and tracking criteria in rollout. 
  Times are per returned gait, including gaits that fail rollout. 
  \methodname{} times are the median of 10 solves; the spread is below 1~ms for every gait.
  The level-ground results for RAPTOR use extended limits of 2{,}000 iterations and 600~s. 
  NC denotes failure to converge, and NR denotes an unreported time. 
  Bold and underline mark the best and second-best values where both solvers report a numerical result.}
  \label{tab:talos_gaits}
  \small
  \setlength{\tabcolsep}{5pt}
  \begin{tabular}{@{}lrrrrrrr@{\qquad}rr@{}}
    \toprule
      & \multicolumn{7}{c}{Level ground (G1)}
      & \multicolumn{2}{c}{Stairs (G2)} \\
    \cmidrule(lr){2-8}\cmidrule(l){9-10}
      & \multicolumn{6}{c}{Solve time per gait (s) $\downarrow$}
      & & & \\
    \cmidrule(lr){2-7}
    Solver
      & March in place & 0.15~m & 0.22~m & 0.26~m & 0.30~m
      & Slow cadence & Passed $\uparrow$
      & Time (s) $\downarrow$ & Passed $\uparrow$ \\
    \midrule
    \methodname{}
      & \textbf{0.170} & \textbf{0.202} & 0.170
      & \textbf{0.201} & \textbf{0.200} & \textbf{0.234}
      & \textbf{6/6} & 0.263 & \textbf{1/1} \\
    RAPTOR~\cite{zhang2024raptor}
      & \underline{8.8} & \underline{8.9} & NC
      & \underline{14.8} & \underline{10.8} & \underline{6.2}
      & \underline{0/6} & NC & \underline{0/1} \\
    \bottomrule
  \end{tabular}
\end{table*}

\subsection{Ablation Studies}
\label{sec:ablations}

\subsubsection{Consistency weight and grid resolution}
On the three Digit reaching tasks (benchmark D1), we vary the dynamics-consistency weight $\kaghf$ and the number of Hermite--Simpson segments $\Nseg$ one at a time (Table~\ref{tab:digit_ablations}). 
Every setting solves all three tasks. 
At $\Nseg=20$, the lowest tracked control effort occurs at $\kaghf=10^6$. 
Increasing the weight to the benchmark value of $10^7$ cuts the median solve time from 48 to 15~ms at a 20\% increase in effort. 
Refining the grid from 20 to 60 segments roughly halves the effort. 
Beyond 60 segments, the gains are smaller: increasing to 200 segments reduces effort by a further 8\% while taking about 50 times as long.

\begin{table}[t]
  \centering
  \caption{Digit reaching ablations (benchmark D1). 
  Each setting solves all three tasks. 
  Time is the median and tracked control effort the mean over the three tasks. The cell with $\kaghf=10^7$ and $\Nseg=20$ is the D1 configuration of Table~\ref{tab:reaching_results}.
  Bold and underline mark the best and second-best values within each sweep.}
  \label{tab:digit_ablations}
  \small
  \setlength{\tabcolsep}{3pt}
  \begin{tabular}{@{}lrr@{\quad}rrr@{}}
    \toprule
    \multicolumn{3}{c}{Fixed $\Nseg=20$}
      & \multicolumn{3}{c}{Fixed $\kaghf=10^7$} \\
    \cmidrule(lr){1-3}\cmidrule(l){4-6}
    $\kaghf$ & Time (ms) $\downarrow$ & Effort $\downarrow$
      & $\Nseg$ & Time (ms) $\downarrow$ & Effort $\downarrow$ \\
    \midrule
    $10^4$ & 430            & 2\,354\,607
           &  20 & \textbf{15}      & 49\,353 \\
    $10^5$ & 89             & 282\,571
           &  40 & \underline{276}  & 30\,536 \\
    $10^6$ & 48             & \textbf{41\,118}
           &  60 & 2\,200           & 23\,747 \\
    $10^7$ & 15             & \underline{49\,353}
           & 100 & 43\,000          & \underline{22\,278} \\
    $10^8$ & \underline{13} & 60\,459
           & 150 & 76\,100          & 23\,054 \\
    $10^9$ & \textbf{10}    & 71\,800
           & 200 & 114\,000         & \textbf{21\,764} \\
    \bottomrule
  \end{tabular}
\end{table}

\subsubsection{Discretization and proximal step size}
On one obstacle-free Kinova reaching task, we compare a fixed proximal step $\prox=10$ with the adaptive schedule in~\eqref{eq:schedule}. 
We use the same outer loop for the Hermite--Simpson and Chebyshev discretizations and allow up to 200 proximal updates. 
For each discretization, we test both its Newton solver and a reference trust-region solver (Table~\ref{tab:proximal_ablation}).

With Hermite--Simpson, every adaptive setting cuts the number of proximal updates from four to two, regardless of the inner solver.
The schedule has a larger effect on the Chebyshev discretization: both inner solvers reach the 200-update limit with the fixed step, whereas every adaptive setting reaches the stopping criterion.
The choice of inner solver also matters on this grid. 
The trust-region solver takes fewer updates than dense Newton at every schedule setting tested.

\begin{table}[t]
  \centering
  \caption{Proximal updates to the stopping criterion on the obstacle-free Kinova task.
  Adaptive columns give the counts obtained over $\nutwo\in\{1.1,1.3,1.5,1.8\}$. 
  NC denotes reaching the 200-update limit. 
  Bold and underline mark the lowest and second-lowest counts in each column, with ties ranked equally.}
  \label{tab:proximal_ablation}
  \small
  \setlength{\tabcolsep}{3pt}
  \begin{tabular}{@{}lrrrrr@{}}
    \toprule
      & \multicolumn{5}{c}{Proximal updates $\downarrow$} \\
    \cmidrule(l){2-6}
      & Fixed & \multicolumn{4}{c}{Adaptive schedule, $\nuone$} \\
    \cmidrule(lr){2-2}\cmidrule(l){3-6}
    Inner solver & $\prox=10$ & 2.1 & 2.5 & 3.0 & 4.0 \\
    \midrule
    \multicolumn{6}{@{}l}{\emph{Hermite--Simpson, 20 segments}} \\
    Banded Newton
      & \textbf{4} & \textbf{2} & \textbf{2} & \textbf{2} & \textbf{2} \\
    Trust region
      & \textbf{4} & \textbf{2} & \textbf{2} & \textbf{2} & \textbf{2} \\
    \addlinespace
    \multicolumn{6}{@{}l}{\emph{Chebyshev, degree 7}~\cite{phlame2025}} \\
    Dense Newton
      & NC & 42--151 & 8--39 & 6--17 & 6--12 \\
    Trust region
      & NC & \underline{19--20} & \underline{5}
           & \underline{4} & \underline{3} \\
    \bottomrule
  \end{tabular}
\end{table}
\section{Conclusion}
\label{sec:conclusion}

This paper introduced \methodname{}, a trajectory optimizer based on the affine geometric heat flow. A rescaled gradient flow motivates its adaptive proximal step. 
For each fixed augmented-Lagrangian subproblem, we bound the number of proximal updates needed to reach a prescribed stationarity tolerance when the inner solves meet a computable accuracy condition. 
Under additional local conditions, the adaptive step reduces the gradient norm superlinearly until that tolerance is reached. 
We also bound the maximum deviation between a computed trajectory and the motion generated by applying its controls to the model from the same
initial state.

Both solver variants solved all 18 constrained Kinova arm scenes, with median solve times of 14--41~ms across the two scene sets.
The same framework coordinated base and arm motion in furnished apartments and produced seven periodic Talos gaits that passed the simulated rollout checks, including stair climbing. 
Future work will evaluate \methodname{} on hardware and extend the trajectory realization bound to contact implicit optimization.

\renewcommand{\bibfont}{\normalfont\small}
{\renewcommand{\markboth}[2]{}%
\printbibliography}

\clearpage
\appendices
\section{Realization: Proofs}
\label{app:proofs}

\subsection{Proof of Lemma~\ref{lem:aghf_descent}}
\label{app:proof_descent}

\begin{proof}
Assumptions~\ref{assum:regularity} and~\ref{assum:con_regularity}, together with the $C^2$ choice of $\cdistc$, imply that $\Lagr\in C^2$.
It suffices that $\homotopy\mapsto\state_{\homotopy}$ be continuously differentiable with values in $C^1([0,\thoriz];\R^{\nx})$ and that each $\state_{\homotopy}$ be $C^2$ in physical time. 
These conditions justify differentiation under the integral sign and integration by parts in~\eqref{eq:descent_variation}.
Set $V(t)=\partial_{\homotopy}\state_{\homotopy}(t)$.
With derivatives of $\Lagr$ evaluated at $(\state_{\homotopy}(t),\dot{\state}_{\homotopy}(t))$, the chain rule and integration by parts give
\begin{align}
  \frac{d}{d\homotopy}\action[\state_{\homotopy}]
  &=
  \int_0^{\thoriz}
  \left(
    \inner{\partial_y\Lagr}{V}
    +\inner{\partial_w\Lagr}{\dot V}
  \right)dt \notag\\
  &=
  \int_0^{\thoriz}
  \inner{\ELop[\state_{\homotopy}](t)}{V(t)}\,dt
  \notag\\
  &\quad+
  \left[\inner{\partial_w\Lagr}{V}\right]_0^{\thoriz},
  \label{eq:descent_variation}
\end{align}
where $\ELop[\state]= \partial_y\Lagr-\frac{d}{dt}\partial_w\Lagr$, with derivatives evaluated along $\state$.
The boundary term vanishes because the endpoints are fixed, so $V(0)=V(\thoriz)=0$.
The same calculation for arbitrary endpoint-preserving variations identifies $\ELop$ as the $L^2$ variational gradient of $\action$.

Substituting~\eqref{eq:aghf_pde}, namely $V=-\ELop[\state_{\homotopy}]$, yields
\begin{equation}\label{eq:descent_rate}
  \frac{d}{d\homotopy}\action[\state_{\homotopy}]
  =
  -\int_0^{\thoriz}
  \norm{\ELop[\state_{\homotopy}](t)}^2\,dt
  \leq 0.
\end{equation}
By continuity, equality holds exactly when $\ELop$ vanishes along the curve, equivalently when $\state_{\homotopy}$ is stationary for $\action$ under fixed-endpoint variations.
\end{proof}

\subsection{Proof of Lemma~\ref{lem:realization}}
\label{app:proof_realization_lemma}

\begin{proof}
Write $\ctrl(t) \defeq \etau(\state(t), \dot{\state}(t))$ and $\etac(t) \defeq \etac(\state(t), \dot{\state}(t))$.
Since $\ctrl \in L^2$ by hypothesis, global Lipschitz continuity of $\drift$ and $\cdist$ (Assumption~\ref{assum:regularity}) gives existence and uniqueness of the integrated path $\intpath$ on $[0, \thoriz]$ in the Carath\'eodory sense.
Inverting the decomposition~\eqref{eq:frame_decomp} along $\state$,
\begin{equation}\label{eq:mismatch_identity}
  \dot{\state}(t)
  = \drift\bigl(\state(t)\bigr)
  + \cdist\bigl(\state(t)\bigr)\,\ctrl(t)
  + \cdistc\bigl(\state(t)\bigr)\,\etac(t)
\end{equation}
for every $t$.
Define the error $e \defeq \state - \intpath$, so $e(0) = \Xzero - \Xzero = 0$ and, subtracting the dynamics of $\intpath$ from~\eqref{eq:mismatch_identity} and integrating,
\begin{multline}\label{eq:error_integral}
  e(t) = \int_0^{t} \Bigl(
      \drift\bigl(\state(\tau)\bigr) - \drift\bigl(\intpath(\tau)\bigr) \\
    + \bigl( \cdist(\state(\tau)) - \cdist(\intpath(\tau)) \bigr) \ctrl(\tau)
    + \cdistc\bigl(\state(\tau)\bigr)\,\etac(\tau)
  \Bigr)\, d\tau.
\end{multline}
Cauchy--Schwarz gives $ \norm{\int_0^t g(\tau)\,d\tau}^2 \leq \int_0^t 1^2\,d\tau
\int_0^t \|g(\tau)\|^2\,d\tau \leq t\int_0^t \norm{g(\tau)}^2\,d\tau$. 
Applying this inequality to~\eqref{eq:error_integral}, then using $(a+b+c)^2 \leq 3(a^2+b^2+c^2)$ and the Lipschitz and uniform bounds, gives:
\begin{multline}\label{eq:error_squared}
  \norm{e(t)}^{2}
  \leq 3 t \int_0^{t} \Bigl(
      \lipdrift^{2} \norm{e(\tau)}^{2}
    + \lipdist^{2} \norm{\ctrl(\tau)}^{2} \norm{e(\tau)}^{2} \\
    + \fcbound^{2} \norm{\etac(\tau)}^{2}
  \Bigr)\, d\tau.
\end{multline}
Bounding $t \leq \thoriz$ and using $\int_0^{\thoriz} \norm{\etac}^{2} \leq \mismen$,
\begin{multline}\label{eq:pre_gronwall}
  \norm{e(t)}^{2}
  \leq 3 \thoriz \int_0^{t}
      \bigl( \lipdrift^{2} + \lipdist^{2} \norm{\ctrl(\tau)}^{2} \bigr) \norm{e(\tau)}^{2}\, d\tau \\
  + 3 \thoriz \fcbound^{2} \mismen.
\end{multline}
The Bellman--Gr\"onwall inequality and $\int_0^{\thoriz} \norm{\ctrl(\tau)}^{2} d\tau \leq \ctrlen$ give
\begin{multline}\label{eq:post_gronwall}
  \norm{e(t)}^{2}
  \leq 3 \thoriz \fcbound^{2} \mismen\,
    e^{3 \thoriz \int_0^{t} ( \lipdrift^{2} + \lipdist^{2} \norm{\ctrl(\tau)}^{2} ) d\tau} \\
  \leq 3 \thoriz \fcbound^{2} \mismen\,
    e^{3 \thoriz ( \lipdrift^{2} \thoriz + \lipdist^{2} \ctrlen )}.
\end{multline}
Taking square roots yields~\eqref{eq:realization_bound}, uniformly in $t \in [0, \thoriz]$.
\end{proof}

\subsection{Proof of Theorem~\ref{thm:bellabbas}}
\label{app:proof_realization}

Before proving Theorem~\ref{thm:bellabbas}, we prove a helpful lemma:
\begin{lem}[Sublevel bounds]\label{lem:sublevel}
Let Assumption~\ref{assum:coercive} hold, and let $\state \in \trajspace$ satisfy $\action[\state] \leq \actbound$.
Write $\etac(t) \defeq \etac(\state(t), \dot{\state}(t))$ and $\ctrl(t) \defeq \etau(\state(t), \dot{\state}(t))$.
Then
\begin{align}
  \int_0^{\thoriz} \norm{\etac(t)}^{2} dt
    &\leq \frac{\actbound + \cob \thoriz}{\kaghf},
    \label{eq:sublevel_etac} \\
  \int_0^{\thoriz} \norm{\ctrl(t)}^{2} dt
    &\leq \frac{\actbound + \cob \thoriz}{\coa} = \uenergy.
    \label{eq:sublevel_u}
\end{align}
\end{lem}
\begin{proof}
By Assumption~\ref{assum:coercive}, the running cost satisfies
\begin{equation}
  \runcost(\state(t),\ctrl(t))
  \geq \coa\norm{\ctrl(t)}^2-\cob.
\end{equation}
Substituting this bound into the action~\eqref{eq:action} gives
\begin{multline*}
  \kaghf\int_0^{\thoriz}\norm{\etac(t)}^2\,dt
  + \coa\int_0^{\thoriz}\norm{\ctrl(t)}^2\,dt \\
  \leq \action[\state]+\cob\thoriz
  \leq \actbound+\cob\thoriz.
\end{multline*}
Both terms on the left are nonnegative, so each is bounded
by $\actbound+\cob\thoriz$.
Dividing by $\kaghf$ and $\coa$, respectively, yields
\eqref{eq:sublevel_etac} and~\eqref{eq:sublevel_u}.
\end{proof}

\begin{proof}
Since $\state^{*}$ is dynamically admissible, $\etac(\state^{*}(t), \dot{\state}^{*}(t)) = 0$ and $\etau(\state^{*}(t), \dot{\state}^{*}(t)) = \ctrl^{*}(t)$ for almost every $t$, so
$\action[\state^{*}] = \int_0^{\thoriz} \runcost(\state^{*}(t), \ctrl^{*}(t))\, dt < \actbound$,
a value independent of $\kaghf$; hence $\state^{*} \in \basin_{\kaghf}$ for every $\kaghf > 0$.
Under Assumptions~\ref{assum:regularity} and~\ref{assum:con_regularity}, the integrand of $\action$ is continuous in $(\state(t), \dot{\state}(t))$, so $\action$ is continuous on $\trajspace$ with respect to the $C^1$ norm and $\basin_{\kaghf} = \action^{-1}\bigl((-\infty, \actbound)\bigr)$ is open.
By Lemma~\ref{lem:aghf_descent}, $\action$ is nonincreasing along the flow, so $\basin_{\kaghf}$ is invariant.
Finally, every $\state \in \basin_{\kaghf}$ satisfies $\action[\state] \leq \actbound$, so Lemma~\ref{lem:sublevel} supplies the hypotheses of Lemma~\ref{lem:realization} with $\mismen = (\actbound + \cob \thoriz)/\kaghf$ and $\ctrlen = \uenergy$, and~\eqref{eq:realization_bound} becomes~\eqref{eq:aghf_bound}.
\end{proof}

\section{Convergence of the Primal Step}
\label{app:finite_time}

This appendix proves Theorem~\ref{thm:primal}.
We establish the regularity needed for the KL inequality, derive objective and step-size bounds, and then prove stationarity and accelerated convergence.
Throughout, the augmented-Lagrangian parameters are fixed, and $\genfun(\dec)=\ALrho(\dec,\mult)$.

\subsection{Subanalytic Functions and the KL Inequality}
\label{app:kl}

\begin{defn}[Subanalytic sets and functions {\cite[Def.~2.1]{bolte2007}}]\label{defn:subanalytic}
A set is \emph{semianalytic} if, locally, it is a finite union of sets defined by finitely many real-analytic equalities and strict inequalities.
It is \emph{subanalytic} if, locally, it is the projection of a relatively compact semianalytic set.
A function on an open domain is subanalytic if its graph is locally subanalytic there.
\end{defn}

Real-analytic functions are subanalytic.
The following result proves that subanalytic functions satisfy the KL inequality:
\begin{thm}[{Bolte--Daniilidis--Lewis
\cite[Thm.~3.1]{bolte2007}}]\label{thm:kl_subanalytic}
Let $\genfun:D\to\R$ be continuously differentiable and subanalytic on an open set $D\subset\R^n$.
At every critical point $\bar z\in D$, there exist a neighborhood $U\subset D$, constants $\klmod,\eta>0$, and an exponent $\klexp\in[0,1)$ such that
\begin{equation}
  \bigl(\genfun(z)-\genfun(\bar z)\bigr)^{\klexp}
  \leq \klmod\norm{\nabla\genfun(z)}
\end{equation}
whenever $z\in U$ and $0<\genfun(z)-\genfun(\bar z)<\eta$.
\end{thm}

The KL exponent and constant may differ between critical points.
To analyze a sequence approaching a critical set, we need one exponent and constant that work for the entire set.
The following lemma obtains them by covering the compact critical set with finitely many KL neighborhoods:
\begin{lem}[Uniform KL on a critical set]
\label{lem:uniform_kl}
Let $\genfun:D\to\R$ be continuously differentiable and subanalytic, and let $\Omega\subset D$ be a compact set of critical points satisfying $\genfun(z)=\limval$ for every $z\in\Omega$.
There exist $\klexp\in(0,1)$ and $\klmod,\varepsilon,\eta>0$ such that
\begin{equation}\label{eq:uniform_kl}
  \bigl(\genfun(z)-\limval\bigr)^{\klexp}
  \leq \klmod\norm{\nabla\genfun(z)}
\end{equation}
whenever $\operatorname{dist}(z,\Omega)<\varepsilon$ and $0<\genfun(z)-\limval<\eta$.
\end{lem}

\begin{proof}
Apply Theorem~\ref{thm:kl_subanalytic} at each point of $\Omega$, choosing positive exponents.
A finite collection of the resulting neighborhoods $U_1,\ldots,U_m$ covers $\Omega$.
Let $\klexp_i,\klmodi{i},\eta_i$ be their constants, and set $\klexp=\max_i\klexp_i,\qquad$, $\klmod=\max_i\klmodi{i},\qquad$, and $\eta=\min\{1,\eta_1,\ldots,\eta_m\}.$
Choose $\varepsilon>0$ so that the $\varepsilon$-neighborhood of $\Omega$ lies in $\bigcup_i U_i\subset D$.
For a point in some $U_i$ with gap $v=\genfun(z)-\limval\in(0,\eta)$,
\begin{equation}
  v^{\klexp}\leq v^{\klexp_i}
  \leq\klmodi{i}\norm{\nabla\genfun(z)}
  \leq\klmod\norm{\nabla\genfun(z)}.
\end{equation}
\end{proof}

\subsection{The Objective Is Subanalytic}
\label{app:objective}

\begin{lem}[Subanalyticity of the objective]
\label{lem:objective_subanalytic}
Suppose $\drift$, $\cdist$, and $\runcost$ are real-analytic, with $\cdist$ of full column rank.
Suppose all constraint functions other than collision avoidance, including endpoint constraints, and any additional objective terms are real-analytic.
Suppose the collision constraints are those of Sec.~\ref{sec:constraints}, using the robot kinematics of Sec.~\ref{sec:models} and fixed sphere, box, or finite point-cloud obstacles.

Let $D\subset\R^{\dimz}$ be an open domain on which these constraints are continuously differentiable with locally Lipschitz gradients.
Fix the multipliers, positive penalty weights, and positive softplus sharpness parameters.
Then the collision constraints are subanalytic on $D$, and $\ALrho(\cdot,\mult)$ is continuously differentiable and subanalytic on $D$.
\end{lem}

\begin{proof}
Each robot sphere center and capsule endpoint has fixed coordinates in a link frame.
Its workspace position is obtained through forward kinematics, whose matrix entries are finite sums and products of analytic joint-transform entries.
Thus these positions are analytic functions of the configuration.

Spheres, boxes, and finite point clouds are subanalytic sets, since they are described by finite combinations of polynomial equalities and inequalities.
Their distance functions are therefore subanalytic by~\cite[Rem.~3.11(1)]{bierstone1988}.
For segment endpoints $a,b$, the distance $\min_{t\in[0,1]} d\bigl((1-t)a+tb,O\bigr)$ is also subanalytic, by minimization over a compact subanalytic parameter set \cite[Rem.~3.11(2)]{bierstone1988}.
The point-cloud constraint aggregates clearances to the $K$ nearest cloud points.
There are finitely many possible neighbor sets, each selected by finitely many distance comparisons.
For each fixed selection, the constraint applies an analytic softmax to the selected clearances.
These finitely many branches give a subanalytic constraint.

To justify the compositions, introduce auxiliary variables for the workspace positions and clearances.
On a sufficiently small ball with closure in $D$, these intermediate values are bounded.
Eliminating the auxiliary variables projects a relatively compact subanalytic graph onto the decision vector and constraint value, preserving subanalyticity.

For the action, write $F=\cdist(y)$, $v=w-\drift(y)$, and $F^\dagger=(F^\top F)^{-1}F^\top$.
The orthonormal completion of~\eqref{eq:frame} gives
\begin{align*}
  \etau(y,w)&=F^\dagger v,\\
  \norm{\etac(y,w)}^2
    &=v^\top(I-FF^\dagger)v.
\end{align*}
Full column rank and the analytic-data hypotheses therefore make the
Lagrangian~\eqref{eq:aghf_lagrangian_general} analytic.
Its Hermite--Simpson discretization remains analytic because it uses affine interpolation and finite weighted sums.

Finally, the softplus is analytic.
The same local composition argument, followed by the finite sums and products in~\eqref{eq:al}, shows that $\ALrho(\cdot,\mult)$ is subanalytic.
Its continuous differentiability follows from the assumed constraint regularity on $D$ and the analyticity of the remaining terms.
\end{proof}

The preceding lemma establishes the subanalyticity needed for the KL analysis.
To use the gradient form of the KL inequality, we also need the augmented Lagrangian to be continuously differentiable.
Collision constraints need not satisfy this requirement everywhere, so we apply the rate analysis on a smooth domain $D$.
For point-to-box constraints, a suitable domain consists of configurations whose collision points lie outside the boxes.
Other collision models may require additional restrictions; for example, changes in the selected point-cloud neighbors can introduce nondifferentiability.
The KL rate below assumes that the iterates eventually remain in a compact subset $K \subset D$.

\subsection{Lower Bounds Part of Theorem \ref{thm:primal}}
\label{app:primal_bounds}

The next lemma supplies the two lower bounds used in the convergence proof: one for the fixed augmented Lagrangian and one for the proximal step size.

\begin{lem}[Lower Bounds Part of Theorem \ref{thm:primal}]
\label{lem:primal_bounds}
Fix the augmented-Lagrangian parameters. 
The Hermite--Simpson weights in~\eqref{eq:hs_action} are positive and sum to $\thoriz$.
Because the dynamics penalty is nonnegative, the discretized action
satisfies $\action(\dec)\geq\thoriz\ell_{\min} \defeq S_{\mathrm{low}}$. 
If additional objective terms are included, assume their sum is bounded below and add that lower bound to $S_{\mathrm{low}}$.
Then
\begin{equation}\label{eq:al_lower_bound}
  \genfun(\dec)
  \geq S_{\mathrm{low}}
       - \sum_{\famidx\in\famset}
         \frac{\norm{\mult_{\famidx}}^2}{2\pen_{\famidx}}
  \defeq \genfun_{\mathrm{low}}.
\end{equation}
For the schedule~\eqref{eq:schedule}, suppose $\schedscale,\schedcone,\schedctwo>0$ and $\zetaone>0>\zetatwo$, and define
\begin{equation}
  t_* \defeq
  \left(
    \frac{\zetaone\schedcone}
         {(-\zetatwo)\schedctwo}
  \right)^{1/(\zetaone-\zetatwo)}.
\end{equation}
Every finite proximal step size satisfies
\begin{equation}\label{eq:prox_lower_bound}
  \proxj\geq\underline{\prox}
  \defeq
  \schedscale
  \left(
    \schedcone t_*^{-\zetaone}
    +\schedctwo t_*^{-\zetatwo}
  \right)>0.
\end{equation}
\end{lem}

\begin{proof}
For an equality constraint $r$ in family $\famidx$,
completing the square gives
\begin{equation}
  \mult_r\row_r+\frac{\pen_{\famidx}}{2}\row_r^2
  =
  \frac{\pen_{\famidx}}{2}
  \left(\row_r+\frac{\mult_r}{\pen_{\famidx}}\right)^2
  -\frac{\mult_r^2}{2\pen_{\famidx}}.
\end{equation}
An inequality contribution has the same lower bound,
since its softplus square is nonnegative.
Summing these bounds gives~\eqref{eq:al_lower_bound}.

For the step-size bound, write
\begin{equation}
  h(t)\defeq
  \schedcone t^{-\zetaone}
  +\schedctwo t^{-\zetatwo},
  \qquad t>0.
\end{equation}
Its derivative is
\begin{equation}
  h'(t)=t^{-\zetaone-1}
  \left(
    -\zetaone\schedcone
    +(-\zetatwo)\schedctwo
       t^{\zetaone-\zetatwo}
  \right).
\end{equation}
The expression in parentheses is strictly increasing and vanishes at $t_*$.
Thus $h$ decreases on $(0,t_*)$ and increases on $(t_*,\infty)$, making $t_*$ its global minimizer.
Substituting $t=\jresj^2+\schedfloor^2$ into $\proxj=\schedscale h(t)$ proves \eqref{eq:prox_lower_bound}.
If $\jresj=\schedfloor=0$, stationarity already holds and no proximal step is needed.
\end{proof}

\subsection{Proof of Theorem~\ref{thm:primal}}
\label{app:proof_primal}

\begin{proof}
The standing regularity assumptions and the smoothness of the softplus imply that $\genfun$ is continuously differentiable on $D$.
Lemma~\ref{lem:primal_bounds} gives
\begin{equation}
  \genfun(\pit_{\inidx})\geq\genfun_{\mathrm{low}},
  \qquad
  \proxj\geq\underline{\prox}>0.
\end{equation}
The Newton procedure starts at $\pit_{\inidx}$ and accepts only decreases of the proximal objective, so its returned update satisfies~\eqref{eq:prox_descent}.

\emph{Stationarity.}
Write $s_{\inidx}=\pit_{\inidx+1}-\pit_{\inidx}$.
Equations~\eqref{eq:prox_error} and~\eqref{eq:prox_accuracy} give
\begin{equation}
  g_{\inidx+1}
  \leq
  \frac{\norm{s_{\inidx}}}{\proxj}
  +\norm{e_{\inidx}}
  \leq
  (1+\kappa_{\mathrm{in}})
  \frac{\norm{s_{\inidx}}}{\proxj}.
\end{equation}
Combining this with~\eqref{eq:prox_descent} yields
\begin{equation}\label{eq:primal_descent_gradient}
  \proxj g_{\inidx+1}^{2}
  \leq
  2(1+\kappa_{\mathrm{in}})^2
  \bigl(
    \genfun(\pit_{\inidx})
    -\genfun(\pit_{\inidx+1})
  \bigr).
\end{equation}
Summing and applying Lemma~\ref{lem:primal_bounds},
\begin{equation}\label{eq:primal_telescope}
  \sum_{\inidx=0}^{N-1}
    \proxj g_{\inidx+1}^{2}
  \leq 2(1+\kappa_{\mathrm{in}})^2\Delta_0.
\end{equation}
Consequently, for $N\geq1$,
\begin{equation}
  \min_{1\leq k\leq N}g_k^2
  \leq
  \frac{2(1+\kappa_{\mathrm{in}})^2\Delta_0}
       {N\underline{\prox}},
\end{equation}
which gives~\eqref{eq:primal_bound}.
If $\Delta_0=0$, descent and proximal accuracy force $s_0=0$ and $g_0=0$, so the initial stopping test already holds.
For an infinite sequence, \eqref{eq:primal_telescope} implies $\sum_{\inidx}g_{\inidx+1}^2<\infty$, hence $g_{\inidx}\to0$.
The decreasing objective values are bounded below and therefore converge to some $\limval$.

\emph{Uniform KL on the tail.}
Under the additional analytic and geometric hypotheses, Lemma~\ref{lem:objective_subanalytic} establishes subanalyticity of $\genfun$ on $D$.
Since the iterates eventually lie in the compact set $K\subset D$, their cluster set $\Omega$ is nonempty and compact.
The limits just proved and continuity imply
\begin{equation}
  \nabla\genfun(\bar{\dec})=0,
  \qquad
  \genfun(\bar{\dec})=\limval
  \qquad(\bar{\dec}\in\Omega).
\end{equation}
Moreover, $\operatorname{dist}(\pit_{\inidx},\Omega)\to0$: otherwise, compactness would give a convergent subsequence staying a positive distance from its own cluster set.
Lemma~\ref{lem:uniform_kl} therefore applies to $\Omega$.
Since $\genfun(\pit_{\inidx})\to\limval$, it yields~\eqref{eq:local_kl_residual} for all sufficiently large $\inidx$.
Choose $\inidx_0$ large enough that \eqref{eq:joint_gradient_bound} also holds.

\emph{Accelerated rate.}
For $\inidx\geq\inidx_0$,
\eqref{eq:primal_descent_gradient} and
\eqref{eq:local_kl_residual} give
\begin{align*}
  \proxj g_{\inidx+1}^{2}
  &\leq
  2(1+\kappa_{\mathrm{in}})^2
  (\lyap_{\inidx}-\lyap_{\inidx+1})\\
  &\leq
  2(1+\kappa_{\mathrm{in}})^2
  \klmod^{1/\klexp}
  g_{\inidx}^{1/\klexp}.
\end{align*}
Before the stopping test holds,
$\schedfloor\leq\midtol<g_{\inidx}$.
Thus~\eqref{eq:joint_gradient_bound} gives
\begin{equation}
  \jresj^2+\schedfloor^2
  \leq(A^2+1)g_{\inidx}^2.
\end{equation}
Keeping the positive first term of
the schedule~\eqref{eq:schedule},
\begin{equation}
  \proxj
  \geq
  \schedscale\schedcone
  (A^2+1)^{-\zetaone}
  g_{\inidx}^{-2\zetaone}.
\end{equation}
Combining the last two estimates proves
\eqref{eq:primal_decay}, with
\begin{equation}\label{eq:primal_acc_constant}
  C_{\mathrm{acc}}
  \defeq
  \sqrt{
    \frac{
      2(1+\kappa_{\mathrm{in}})^2
      \klmod^{1/\klexp}}
    {\schedscale\schedcone}}
  (A^2+1)^{\zetaone/2}.
\end{equation}

Finally, let $\chi=C_{\mathrm{acc}}^{1/(p-1)}$.
Since $g_{\inidx}\to0$, increase $\inidx_0$ if necessary so that $\chi g_{\inidx_0}<1$.
Equation~\eqref{eq:primal_decay} becomes
\begin{equation}
  \chi g_{\inidx+1}
  \leq(\chi g_{\inidx})^p.
\end{equation}
Iterating this inequality until the stopping test is met gives
\begin{equation}
  \chi g_{\inidx_0+k}
  \leq
  (\chi g_{\inidx_0})^{p^k}.
\end{equation}
When $g_{\inidx_0}>\midtol$, solving $(\chi g_{\inidx_0})^{p^k}\leq\chi\midtol$ for $k$ yields~\eqref{eq:local_primal_bound}.
If $g_{\inidx_0}\leq\midtol$, the stopping test already holds.
\end{proof}

\begin{lem}[A sufficient condition for residual control]
\label{lem:residual_control}
Under the regularity of
Lemma~\ref{lem:objective_subanalytic}, let $z^\star\in D$
be a feasible stationary point of $\genfun$.
Suppose $\genfun$ is twice continuously differentiable
near $z^\star$ and
$\nabla^2\genfun(z^\star)\succ0$.
Then there exist a neighborhood $U$ of $z^\star$ and
$A\geq1$ such that
\[
  r(z,\mult)\leq A\norm{\nabla\genfun(z)}
  \qquad(z\in U).
\]
\end{lem}

\begin{proof}
The joint residual is the norm of a vector containing
the gradient, weighted equality residuals, and positive
parts of weighted inequality residuals.
It is therefore locally Lipschitz under the stated
regularity.
Feasibility and stationarity give $r(z^\star,\mult)=0$,
so, after restricting to a small ball,
\[
  r(z,\mult)\leq L_r\norm{z-z^\star}.
\]
Positive definiteness and continuity of the Hessian give
$\nabla^2\genfun(z)\succeq mI$ on a smaller convex ball
for some $m>0$.
Since $\nabla\genfun(z^\star)=0$,
\[
  m\norm{z-z^\star}^2
  \leq
  \inner{\nabla\genfun(z)}{z-z^\star}
  \leq
  \norm{\nabla\genfun(z)}\norm{z-z^\star}.
\]
Thus
$r(z,\mult)\leq(L_r/m)\norm{\nabla\genfun(z)}$,
and $A=\max\{1,L_r/m\}$ suffices.
\end{proof}

This lemma supplies a sufficient local condition for
residual control; applying it to the accelerated rate
requires the relevant iterates to lie in its neighborhood.
\section{Experimental Setup}
\label{app:experimental_setup}

Each benchmark identifier in Sec.~\ref{sec:experiments} denotes
a problem variant. 
Table~\ref{tab:problems} specifies what \methodname{} optimizes, and Table~\ref{tab:settings} gives the discretization and numerical settings for that variant. 
For example, K1 and K2 use the same Kinova scenes, constraints, and initial guess; K2 also penalizes control effort.
Appendix~\ref{app:comparison_protocols} gives the baseline configurations and success criteria.

\paragraph{Problem formulations}
All benchmarks use the model in Sec.~\ref{sec:models}.
The dimension $\nq$ counts the configuration coordinates used for planning, including the mobile base on TidyBot. 
For Talos, we plan over 18 coordinates with the model rooted at the stance foot.
A zero running cost denotes the kinetic variant, which retains the dynamics-consistency penalty. 
The full variant penalizes control effort through $\ctrl\tran\ctrlweight\ctrl$. 
The Talos gait problems use the term $w_a$ term in \eqref{eq:full_running_cost}.

\begin{table*}[t]
  \centering
  \caption{Problem formulations for the benchmarks in Sec.~\ref{sec:experiments}.
  EE denotes the end effector. 
  A soft EE goal enters the terminal cost, while an equality goal enters as a terminal constraint.
  Interpolation is linear between the prescribed endpoint states.
  A constant guess repeats the start state over the horizon.}
  \label{tab:problems}
  \footnotesize
  \setlength{\tabcolsep}{4pt}
  \begin{tabular}{@{}llllll@{}}
    \toprule
    ID & Robot ($\nq$) & Running cost & Path constraints
       & Endpoint conditions & Initial guess \\
    \midrule
    K1 & Kinova (7) & $0$
       & state bounds, torque, collision & prescribed & interpolation \\
    K2 & Kinova (7) & $\ctrl\tran\ctrlweight\ctrl$
       & state bounds, torque, collision & prescribed & interpolation \\
    D1 & Digit (22) & $\ctrl\tran\ctrlweight\ctrl$
       & none & prescribed & interpolation \\
    \addlinespace
    S1 & Kinova (7) & $0$ & collision, boxes
       & prescribed & interpolation \\
    S2 & Kinova (7) & $0$ & collision, boxes
       & EE goal, soft & constant \\
    S3 & Kinova (7) & $0$ & collision, boxes
       & EE goal, equality & constant \\
    S4 & Kinova (7) & $0$ & collision, point cloud
       & prescribed & interpolation \\
    S5 & Kinova (7) & $0$ & collision, point cloud
       & EE goal, soft & constant \\
    S6 & Kinova (7) & $0$ & collision, point cloud
       & EE goal, equality & constant \\
    \addlinespace
    T1 & TidyBot (10) & $0$ & collision, point cloud
       & EE goal, soft & constant \\
    T2 & TidyBot (10) & $\ctrl\tran\ctrlweight\ctrl$ & collision, point cloud
       & EE goal, soft & constant \\
    \addlinespace
    G1 & Talos (18) & posture & gait constraints
       & periodic with impact & standing pose \\
    G2 & Talos (18) & posture & gait constraints, stair collision
       & periodic with impact & standing pose \\
    \bottomrule
  \end{tabular}
\end{table*}

For G1 and G2, the gait constraints include state and torque bounds, a contact wrench cone, task-space bounds, and foot-orientation constraints (Table~\ref{tab:problems}). 
Both endpoints are free. 
The terminal state must satisfy the landing conditions and, after impact and leg exchange, match the initial state. We initialize the entire trajectory at a standing pose. 
G2 additionally checks the swing foot against the stair geometry.

\paragraph{Discretization and solver settings}
Table~\ref{tab:settings} gives the number of segments $\Nseg$, the horizon $\thoriz$, and the dynamics-consistency weight $\kaghf$.
The three sampling columns count additional evaluations between adjacent nodes. 
Thus, for K1 and K2, state bounds are checked at five intermediate times per segment, while torque and collision constraints are checked only at the nodes.

\begin{table*}[t]
  \centering
  \caption{Numerical settings and collision geometry by benchmark.
  In the sampling columns, zero means that the constraint is evaluated only at nodes. 
    A dash means that the corresponding constraint family is absent.}
  \label{tab:settings}
  \footnotesize
  \setlength{\tabcolsep}{4pt}
  \begin{tabular}{@{}lcccrrrlll@{}}
    \toprule
      & & & & \multicolumn{3}{c}{Intermediate samples per segment}
      & \multicolumn{2}{c}{Collision geometry} & \\
    \cmidrule(lr){5-7}\cmidrule(lr){8-9}
    ID & $\Nseg$ & $\thoriz$ (s) & $\kaghf$
       & State & Torque & Collision & Robot & Obstacles & Dynamics backend \\
    \midrule
    K1, K2 & 20 & 2 & $10^5$
       & 5 & 0 & 0 & capsules & spheres, boxes & code-generated \\
    D1 & 20 & 2 & $10^7$
       & -- & -- & -- & -- & -- & runtime \\
    \addlinespace
    S1 & 20 & 2 & $10^3$
       & -- & -- & 2 & capsules, $\rcap=0.085$~m & boxes & code-generated \\
    S2, S3 & 20 & 2 & $10^3$
       & -- & -- & 3 & capsules & boxes & code-generated \\
    S4 & 20 & 2 & $10^3$
       & -- & -- & 2 & spheres & point cloud, 16 nearest & code-generated \\
    S5, S6 & 20 & 2 & $10^3$
       & -- & -- & 3 & spheres & point cloud, 16 nearest & code-generated \\
    \addlinespace
    T1, T2 & 20 & 2 & $10^3$
       & -- & -- & 0 & spheres on arm and base & point cloud & runtime \\
    \addlinespace
    G1 & 14 & 0.4 (0.55 slow) & $3\times10^4$
       & 0 & 0 & -- & -- & -- & runtime \\
    G2 & 14 & 0.5 & $10^4$
       & 0 & 0 & 0 & sole points & stair boxes & runtime \\
    \bottomrule
  \end{tabular}
\end{table*}

The Digit ablation in Sec.~\ref{sec:ablations} varies $\kaghf$ and
$\Nseg$ from the D1 settings above. 
The proximal-step ablation uses a separate obstacle-free Kinova reaching task, with either 20 Hermite--Simpson segments or a degree-7 Chebyshev discretization.

\paragraph{Stopping}
The outer loop stops when the feasibility and stationarity tests hold, or when an outer-iteration or wall-clock limit is reached. 
Except for benchmarks G1 and G2 and the proximal-step ablation, we also terminate the loop when the merit, defined as the gradient norm plus $1000$ times the constraint violation, has not decreased by $5\%$ over 10 consecutive outer iterations. 
In every case the solver returns its current iterate, and the success test scores that trajectory.

\section{Comparison Protocols}
\label{app:comparison_protocols}

Table~\ref{tab:baselines} identifies the comparison methods and success criteria for the benchmarks in Appendix~\ref{app:experimental_setup}. 
For locally tuned baselines, we specified the search grid and selection rule before running the search. 
We selected the configuration with the most successful scenes, breaking ties by mean solve time. 
We then varied stopping tolerances and, when a cap limited convergence, the iteration budget. 
The tuning tables distinguish the initial grid winner from the configuration ultimately reported in the main comparison.

Local timings measure time spent in the solver on an AMD Ryzen~9 5950X. 
\methodname{} uses four threads, and the baselines use their respective threading settings. 
Timings for acados exclude per-robot code generation. 
Tracked control effort is the integral of the squared norm of the control applied during rollout.

For the SPARROWS box comparison (benchmark S1), we ran the six baselines of~\cite{michaux2024splanning} again on our machine (Appendix~\ref{app:sparrows_baselines}).

\begin{table*}[t]
  \centering
  \caption{Baseline configurations and success criteria by benchmark.
    The last two columns describe locally evaluated trajectories.
    PD $a$ denotes $K_p=K_d=a$, and PD $a/b$ denotes $K_p=a$ and $K_d=b$. 
    A dash indicates that no external baseline was evaluated.}
  \label{tab:baselines}
  \footnotesize
  \setlength{\tabcolsep}{4pt}
  \begin{tabular}{@{}l
    >{\raggedright\arraybackslash}p{0.31\textwidth}
    >{\raggedright\arraybackslash}p{0.14\textwidth}
    >{\raggedright\arraybackslash}p{0.41\textwidth}@{}}
    \toprule
    ID & Baselines and configurations & Rollout & Success criterion \\
    \midrule
    K1, K2
      & MAGMA and BLAZE~\cite{blaze2025} with their reported
        configurations. Local searches for
        acados~\cite{verschueren2022acados} and
        Aligator~\cite{jallet2025proxddp}.
      & PD 100
      & Terminal state error below $0.05$ in the max norm and torques within limits. 
      The benchmark widens joint position and velocity bounds by $0.5$~rad and $0.5$~rad/s, respectively, and checks that joint frames stay outside obstacles shrunk by 5~cm. \\
    D1
      & PHLAME, Crocoddyl, and Aligator use the configurations
        selected in~\cite{phlame2025}. Local searches for acados
        and RAPTOR~\cite{zhang2024raptor}.
      & PD 100
      & Terminal state error below $0.05$ in the max norm on the three obstacle-free reaching tasks. \\
    \addlinespace
    S1
      & SPARROWS, ARMTD, CHOMP, TrajOpt, MPOT, and cuRobo, run again with
        their authors' code and the settings of~\cite{michaux2024sparrows}.
      & PD 10, 1~ms samples (\methodname{}); planned motion (baselines)
      & Final joint position and velocity errors below $0.1$~rad and $0.1$~rad/s, respectively. 
      The robot remains collision-free against the ground-truth meshes at every sample. \\
    S2, S3
      & ---
      & PD 10, 1~ms samples
      & End effector within 10~mm of the target and no collision with the ground-truth meshes at any sample. \\
    S4
      & ---
      & PD 10, 1~ms samples
      & Same joint position and velocity tolerances as S1.
        The planner uses the point cloud, and the rollout is checked against the ground-truth meshes at every sample. \\
    S5, S6
      & ---
      & PD 10, 1~ms samples
      & End effector within 10~mm of the target. 
      As in S4, the planner uses the point cloud and the rollout is checked against the ground-truth meshes. \\
    T1, T2
      & ---
      & PD 100
      & End effector within 10~mm of the target and no contact between the robot geometry and any scene point. \\
    \addlinespace
    G1
      & RAPTOR's periodic gait formulation~\cite{zhang2024raptor},
        with default and extended solver limits.
      & Feedforward and PD 80/5, 801 samples
      & The step closes after impact and leg exchange. 
      During rollout, the center of pressure stays within the stance foot, torques stay within limits, and tracking error remains below $0.05$~rad. \\
    G2
      & RAPTOR, evaluated on the stair-climbing task.
      & Feedforward and PD 80/5, 801 samples
      & Same periodicity, contact, torque, and tracking checks as G1. 
      Stair clearance is also checked at the interior trajectory nodes. \\
    \bottomrule
  \end{tabular}
\end{table*}

\subsection{Kinova Arm Comparisons}

\subsubsection{Sphere scenes}
We tuned Aligator, acados, and both variants of \methodname{} on
five of the ten sphere scenes (benchmarks K1 and K2). 
We then evaluated the selected configurations on all ten scenes. Each solver started from a straight-line interpolation between the endpoint states. 
Table~\ref{tab:kinova_baseline_tuning} reports the baseline searches.

\paragraph{Aligator}
The original Aligator configuration reached the goals but violated the state bounds.  
We added those bounds and tested 81 combinations of objective weights and initial penalty values at three stopping tolerances. We then varied the tolerance and the number of stages.
The initial grid winner used 2{,}000 stages. 
Reducing this to 400 and setting $\epsilon=10$ preserved success on all ten scenes and reduced mean solve time from 386 to 27.5~s. We report the 400-stage configuration.

\paragraph{acados}
We used multiple-shooting SQP with hard state bounds and a terminal equality. 
With hard collision constraints, the best of 24 initial configurations solved one of the five tuning scenes. 
We therefore added clearance slacks with an $\ell_1$ penalty and tested stage counts from 10 to 80, slack weights of $10^5$ and $10^6$, and solver tolerances. 
At 80 stages and slack weight $10^6$, relaxing the tolerance to $10^{-1}$ retained all ten successes. 
A further increase to $1$ lost one scene.

\begin{table*}[t]
  \centering
  \caption{Kinova sphere tuning for Aligator and acados. 
  The tuning set contains five scenes, and the full set contains ten, including those five. 
  A dash marks an unreported value.
  In each panel, bold and underline mark the best and second-best distinct full-set success counts. 
  Time and effort are ranked among configurations that solve all ten scenes and report the corresponding metric.}
  \label{tab:kinova_baseline_tuning}
  \footnotesize
  \setlength{\tabcolsep}{5pt}
  \begin{tabular}{@{}lrrrrr@{}}
    \toprule
    Configuration & Tuning $\uparrow$ & Full set $\uparrow$
      & Mean time (s) $\downarrow$ & Median time (s) $\downarrow$
      & Effort $\downarrow$ \\
    \midrule
    \multicolumn{6}{@{}l}{\emph{Aligator, 2{,}000 stages unless specified}} \\
    Original parameters
      & 0/5 & 0/10 & -- & -- & -- \\
    Other weight combinations
      & $\leq 4/5$ & -- & -- & -- & -- \\
    Selected weights, $\epsilon=10^{-3}$ (original tolerance)
      & 5/5 & \textbf{10/10} & 402 & -- & \underline{681} \\
    Selected weights, $\epsilon=10^{-2}$ (initial grid winner)
      & 5/5 & \textbf{10/10} & 386 & -- & \underline{681} \\
    Selected weights, $\epsilon=10$
      & -- & \textbf{10/10} & \underline{181} & -- & \underline{681} \\
    Selected weights, $\epsilon=10^2$
      & -- & \underline{9/10} & 75 & -- & -- \\
    400 stages, $\epsilon=10$ (reported)
      & -- & \textbf{10/10} & \textbf{27.5} & -- & \textbf{636} \\
    \midrule
    \multicolumn{6}{@{}l}{\emph{acados, 80 stages and slack weight $10^6$
      for the tolerance sweep}} \\
    40 stages, slack weight $10^5$
      & 4/5 & \underline{9/10} & 5.9 & 4.9 & 363 \\
    Increase only stage count or only slack weight
      & $\leq 4/5$ & -- & -- & -- & -- \\
    $\epsilon=10^{-6}$ (library default)
      & 5/5 & \textbf{10/10} & 23.3 & \underline{15.4} & \textbf{373} \\
    $\epsilon=10^{-3}$ (initial grid winner)
      & 5/5 & \textbf{10/10} & \underline{8.7} & \textbf{7.2}
      & \underline{374} \\
    $\epsilon=10^{-1}$ (reported)
      & -- & \textbf{10/10} & \textbf{3.5} & -- & -- \\
    $\epsilon=1$
      & -- & \underline{9/10} & 1.4 & -- & -- \\
    \bottomrule
  \end{tabular}
\end{table*}

\paragraph{\methodname{}}
We fixed the default configurations used in the main comparison
before tuning. 
To measure their sensitivity, we tested 54 configurations per variant using the same five tuning scenes.
We varied $\kaghf\in\{10^4,10^5,10^6\}$, the initial penalty $\rho_0\in\{10^3,10^4,10^5\}$, and $\Nseg\in\{20,40\}$. 
The feasibility tolerances were $\{10^{-1},10^{-2},10^{-3}\}$ for the kinetic variant and $\{10^{-3},10^{-4},10^{-5}\}$ for the full variant. 
Of the 54 configurations, 53 kinetic and 48 full configurations solved all five tuning scenes. 
On the full set, the kinetic grid winner missed one scene in every repeat, while the kinetic default solved all ten (Table~\ref{tab:kinova_method_tuning}).

\begin{table*}[t]
  \centering
  \caption{\methodname{} defaults and grid winners on the ten Kinova sphere scenes, evaluated over five repeats. 
  Bold and underline rank distinct success counts within each variant. 
  Time and effort are ranked when both configurations solve all ten scenes.}
  \label{tab:kinova_method_tuning}
  \footnotesize
  \setlength{\tabcolsep}{5pt}
  \begin{tabular}{@{}llrrrrrrrr@{}}
    \toprule
    Variant & Configuration & $\kaghf$ & $\rho_0$ & $\Nseg$
      & Feas.\ tol. & Solved $\uparrow$ & Mean (ms) $\downarrow$
      & Median (ms) $\downarrow$ & Effort $\downarrow$ \\
    \midrule
    Kinetic & Default     & $10^5$ & $10^4$ & 20 & $10^{-2}$
      & \textbf{10/10}    & 24.9 & 23.8 & 871 \\
    Kinetic & Grid winner & $10^4$ & $10^4$ & 40 & $10^{-1}$
      & \underline{9/10}  & 24.3 & 6.2  & 986 \\
    \addlinespace
    Full & Default        & $10^5$ & $10^4$ & 20 & $10^{-4}$
      & \textbf{10/10} & \underline{44.8} & \underline{41.8}
      & \textbf{639} \\
    Full & Grid winner    & $10^6$ & $10^3$ & 20 & $10^{-3}$
      & \textbf{10/10} & \textbf{32.2} & \textbf{28.8}
      & \underline{804} \\
    \bottomrule
  \end{tabular}
\end{table*}

\subsubsection{Box scenes}
\begin{figure}[t]
  \centering
  \includegraphics[width=\columnwidth]{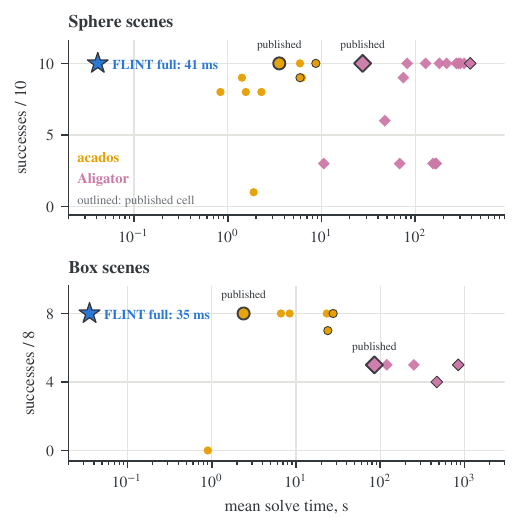}
  \caption{Kinova configuration searches for acados and Aligator (benchmarks K1 and K2). 
    Each point gives the number of scenes solved and mean solve time for one configuration on spheres (left) or boxes (right).
    Outlines mark the configurations used in the main comparison.
    The full variant of \methodname{} is shown for reference.}
  \label{fig:frontier}
\end{figure}

We transferred the sphere configurations to the eight box scenes.
Both baselines evaluated joint-frame clearance using a smooth maximum over the six box-face distances, with smoothing parameter 100. 
For acados, we reduced the slack weight to $10^4$ and swept the stopping tolerance. 
At $\epsilon=10$, acados solved all eight scenes in 2.39~s on average. 
At $\epsilon=100$, it solved none. 
Aligator returned solutions on the same five scenes for $\epsilon\in\{0.1,1,10\}$. 
The reported setting, $\epsilon=10$, averaged 85.4~s over those five returns. 
The other three runs reached the 1{,}800~s limit. Figure~\ref{fig:frontier} shows the configuration searches on both scene sets.

\subsubsection{SPARROWS scenes}
\label{app:sparrows_baselines}
We ran the six planners of benchmark S1 again on the 300 SPARROWS scenes, on the machine that times \methodname{}: an AMD Ryzen~9 5950X with 16 cores, 125~GB of memory, and one NVIDIA RTX A6000 GPU.
The planners ran one at a time, with one run per scene.
Each planner used its authors' public code and the settings reported in~\cite{michaux2024sparrows}.
Where the paper does not fix a setting, we used the value in the public code.
The robot is the Kinova Gen3 without a gripper, and self-collision is not checked, as in~\cite{michaux2024sparrows}.

One test scored all planners. It is the success test of the simulator of~\cite{michaux2024sparrows}.
A run succeeds if the final joint position error is below 0.1~rad, the final joint velocity error is below 0.1~rad/s when the planner returns velocities, and the collision meshes of the robot touch no box at any sample.
Between returned waypoints, the motion is a straight line in joint space.
It is sampled every 1~ms of motion when the planner gives times, and at 500 points per segment when it does not, which is one 0.5~s simulator step per segment.
At least one sample falls in every 0.001~rad of joint motion.
The test ignores the planners' own success flags. It also scores a returned trajectory when the solver did not report convergence, as it does for \methodname{}.
For \methodname{}, the test scores the tracked rollout of Table~\ref{tab:baselines}.
No time below includes loading the robot model or building the scene.

SPARROWS and ARMTD use the code of~\cite{michaux2024splanning} with the reachable sets that it ships (maximum acceleration $\pi/9$~rad/s$^2$), a limit of 0.5~s per planning step, at most 150 steps, and Ipopt with MA27.
The time is the wall time of one planning step, including the construction of the reachable sets and constraints, averaged over the steps of a run.
The SPARROWS goal counts equal those of the authors' stored runs of this experiment.

For cuRobo~\cite{sundaralingam2023curobo}, we used the authors' fork at its August 2024 commit, which includes cuRobo release 0.7.4, with the call of their comparison script: 10 attempts, a 2~s limit, and the graph planner and trajectory fine-tuning enabled.
Before the timed call, cuRobo's warm-up runs and the same problem is solved once without timing.
The warm-up alone does not prepare the joint-space fine-tuning solver, so that about half of the timed calls would include a one-time set-up of about 0.75~s.
The time is cuRobo's own solve time.
cuRobo's results vary slightly between runs: an earlier run of the same configuration, with the warm-up alone, gave a different verdict in 6 of the 300 scenes.
The fork's April 2024 commit accepts a final joint error of up to 0.22~rad, because it compares the squared error norm with 0.05.
Under our test, that version reaches 25, 24, and 19 goals. Its own success flag, which uses the looser tolerance, holds in 65, 57, and 33 runs, near the published 59, 45, and 22.

TrajOpt~\cite{schulman2014trajopt} is the Tesseract implementation (tesseract\_planning 0.21.7, trajopt 0.7.0) with 30 waypoints, a straight-line initial guess, a 0.05~m safety margin for the collision cost and constraint, and a 30~s limit.
The other values are the Tesseract defaults. TrajOpt runs on one thread.
The time covers the construction of the problem and the optimization.
TrajOpt's own convergence flag holds in 58, 34, and 13 runs, fewer than the goals that it reaches under our test.

MPOT~\cite{le2023mpot} is the authors' public adaptation of MPOT to the Kinova arm, with 10 plans per goal and limits of 1{,}000 inner and 1{,}000 outer iterations.
It returns the lowest-cost plan that its own check finds free of collision, or the lowest-cost plan if none is free.
Its robot model has six collision spheres and no geometry between them, which explains most of its collisions under the mesh test.
The time is that of the optimization loop on the GPU.

CHOMP~\cite{zucker2013chomp} is the MoveIt~1.1.16 planner with the settings of~\cite{michaux2024sparrows}: collision clearance 0.2~m, collision threshold 0.007, quintic-spline initialization, failure recovery, and a 100~s limit.
The Kinova MoveIt configuration gives the other values. CHOMP runs on one thread.
The time is CHOMP's processing time. It does not include the construction of the distance field, which takes 0.8 to 1.5~s per scene.

Our counts differ from the published ones in three places.
cuRobo reaches more goals with the newer code, TrajOpt reaches more because the test scores every returned trajectory, and the CHOMP counts lie between those of~\cite{michaux2024sparrows} and~\cite{michaux2024splanning}, which disagree with each other.

\begin{table*}[t]
  \centering
  \caption{Hardware and solve times on the SPARROWS box scenes (benchmark S1), for the results of Table~\ref{tab:sparrows_box}.
    Times are medians over the runs that return a trajectory, with the 25th--75th percentiles in parentheses.}
  \label{tab:sparrows_times}
  \small
  \setlength{\tabcolsep}{5pt}
  \begin{tabular}{@{}lllrrr@{}}
    \toprule
      & & & \multicolumn{3}{c}{Time (ms) at 10, 20, and 40 obstacles} \\
    \cmidrule(l){4-6}
    Planner & Hardware & Time measured & 10 & 20 & 40 \\
    \midrule
    \methodname{} & CPU, 4 threads & complete solve
      & 2.8\iqr{0.2}{9.1} & 11\iqr{3.8}{27} & 35\iqr{12}{43} \\
    SPARROWS\textsuperscript{*}~\cite{michaux2024sparrows} & GPU and CPU & one planning step
      & 96\iqr{90}{110} & 118\iqr{102}{138} & 147\iqr{130}{174} \\
    ARMTD\textsuperscript{*}~\cite{holmes2020armtd} & GPU and CPU & one planning step
      & 134\iqr{120}{146} & 224\iqr{200}{254} & 374\iqr{345}{401} \\
    CHOMP~\cite{zucker2013chomp} & CPU, 1 thread & complete trajectory
      & 111\iqr{89}{421} & 489\iqr{110}{800} & 664\iqr{175}{951} \\
    TrajOpt~\cite{schulman2014trajopt} & CPU, 1 thread & complete trajectory
      & 602\iqr{102}{1{,}830} & 3{,}590\iqr{1{,}330}{6{,}490} & 8{,}060\iqr{5{,}480}{10{,}900} \\
    MPOT~\cite{le2023mpot} & GPU & complete trajectory
      & 11{,}000\iqr{10{,}600}{11{,}200} & 19{,}400\iqr{18{,}600}{19{,}700} & 35{,}500\iqr{34{,}000}{36{,}300} \\
    cuRobo~\cite{sundaralingam2023curobo} & GPU & complete trajectory
      & 219\iqr{203}{223} & 233\iqr{228}{239} & 255\iqr{246}{259} \\
    \bottomrule
  \end{tabular}
\end{table*}

\subsection{Digit Reaching Comparisons}

\begin{figure}[t]
  \centering
  \includegraphics[width=\columnwidth]{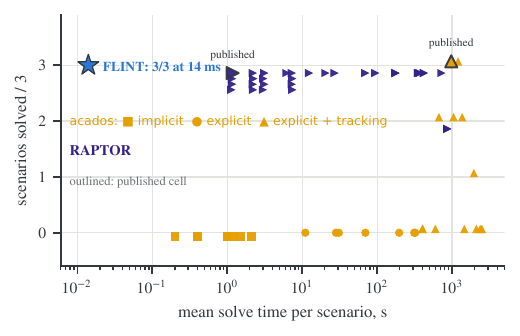}
  \caption{Digit configuration searches for acados and RAPTOR (benchmark D1). 
    Each point gives the number of reaching tasks solved and mean solve time for one configuration. 
    Of the configurations shown, 24 of 31 for acados solve no task, while 30 of 32 for RAPTOR solve all three. Outlines mark the configurations used in the main comparison.}
  \label{fig:digit}
\end{figure}

For the three Digit tasks (benchmark D1), we used the configurations selected by PHLAME~\cite{phlame2025} for PHLAME, Crocoddyl, and Aligator. 
We tuned acados and RAPTOR on the same tasks. Figure~\ref{fig:digit} shows how their success counts and solve times varied across configurations.

\paragraph{acados}
The initial search tested 50, 100, and 200 shooting stages, two globalization strategies, and tolerances of $10^{-6}$ and $10^{-4}$,
with a cap of 500 SQP iterations. 
None of the implicit-integration configurations solved a task. 
The configuration that solved all three most quickly used 200 stages, explicit Runge--Kutta integration with five substeps, and a state-tracking cost of weight one relative to the initial trajectory. 
The Levenberg--Marquardt parameter and solver tolerance were both $10^{-4}$, with a cap of 1{,}500 iterations. 
Restoring the 500-iteration cap reduced success to two of three tasks.

\paragraph{RAPTOR}
We used one B\'ezier curve per joint, fixed the terminal joint positions and velocities, and retained RAPTOR's torque cost and exact Hessians. 
The initial grid tested degrees 5 and 7, 32 and 64 sample points, and Ipopt tolerances of $10^{-3}$ and $10^{-6}$.
All eight configurations reached the 5{,}000-iteration cap, although six returned trajectories that passed all three rollout tests. 
This distinction matters on Digit: the parameterization fixes the endpoints, so a trajectory can reach the goal while its control effort is still decreasing.

We therefore varied Ipopt's stopping tolerance and the number of sample points. 
At tolerance one, a degree-4 curve with four samples converged on all three tasks in 1.2~s on average. We use that configuration in the main comparison. 
A degree-5 curve with 32 samples took 7.3~s and reduced tracked effort from 61{,}728 to 31{,}859.

\subsection{Talos Walking Comparisons}

We evaluated RAPTOR on level ground (benchmark G1) and stairs (benchmark G2). 
For level ground, we used RAPTOR's periodic single-step formulation with the physical dimensions of the stance foot, zero initialization, and one deterministic run per gait. 
All six runs reached the default limit of 100 iterations with a 100~s time budget. 
Raising the limits to 2{,}000 iterations and 600~s allowed five gaits to converge. 
Varying the Ipopt tolerance over $\{10^{-2},1,10^2\}$ with the constraint-violation tolerance fixed at $10^{-4}$ left those solutions unchanged.
The stair trial produced no passing gait.

\end{document}